%% file: main.tex
\pdfoutput=1
\documentclass[letterpaper]{article}
\usepackage{aaai2027}
\usepackage[hyphens]{url}
\usepackage{graphicx}
\usepackage{natbib}
\usepackage{caption}
\usepackage{amsmath,amssymb,amsfonts,mathtools}
\usepackage{bm}
\usepackage{xspace}
\usepackage{booktabs}
\usepackage{multirow}

\pdftrailerid{}
\newcommand{\method}{\textsc{TTR}\xspace}

\newcommand{\E}{\mathbb{E}}
\newcommand{\Prob}{\mathbb{P}}
\newcommand{\ind}{\mathbf{1}}

\newcommand{\traj}{\tau}

\newcommand{\Dsrc}{\mathcal{D}_{\mathrm{src}}}
\newcommand{\Daug}{\mathcal{D}_{\mathrm{aug}}}
\newcommand{\Droll}{\mathcal{D}_{\mathrm{roll}}}
\newcommand{\Dsucc}{\mathcal{D}_{\mathrm{succ}}}
\newcommand{\Dfail}{\mathcal{D}_{\mathrm{fail}}}
\newcommand{\Drep}{\mathcal{D}_{\mathrm{rep}}}
\newcommand{\Dtrain}{\mathcal{D}_{\mathrm{train}}}

\newcommand{\noopsort}[1]{}
\DeclareMathOperator*{\argmin}{arg\,min}
\DeclareMathOperator*{\argmax}{arg\,max}

\title{Targeted Trajectory Repair for Failure-Aware Demonstration Augmentation}
\author{%
    Xinyang Sui, Kuifan Chen, Mingyang Li, Haofan Xu, Xinzhe Chen, Haowen Sun,\\
    Tianyang Wu, Chenyang Miao, Qiongjie Cui, Xingyu Chen, Zeyang Liu\corresponding, Xuguang Lan\corresponding
}
\affiliations{%
    State Key Laboratory of Human-Machine Hybrid Augmented Intelligence,\\
    Institute of Artificial Intelligence and Robotics,\\
    Xi'an Jiaotong University\\
    xinyangsui@stu.xjtu.edu.cn, zeyang.liu@xjtu.edu.cn, xglan@mail.xjtu.edu.cn
}

\usepackage{array,tabularx,algorithm,algpseudocode}
\newcommand{\Cfit}{\mathcal{C}_{\mathrm{fit}}}
\newcommand{\Ccal}{\mathcal{C}_{\mathrm{cal}}}

\nocopyright
\begin{document}

\maketitle

\begin{abstract}
Demonstration augmentation supports learning robot manipulation policies from a small set of successful demonstrations. These methods transfer complete trajectories to new object poses or scene configurations, improving spatial generalization while reducing data collection cost. However, existing augmentation methods generate additional data independently of the policy's learning progress, leading much of the added data to repeat behaviors the policy has already learned while adding little data to the task phases it performs poorly. We propose \textbf{Targeted Trajectory Repair} (\method), a failure-aware demonstration augmentation framework that uses policy failures exposed in simulation to guide targeted repair generation. \method rolls out an initial policy in task-matched physics simulation, uses a learnable Score Policy to localize where failed executions begin to deviate, and selects recoverable states preceding these failures. A motion planner then generates task-completing repair suffixes from the selected states. Only successful repairs are retained and combined with the original and augmented demonstrations for weighted retraining before deployment on the real robot. Experiments on 18 manipulation tasks across ManiSkill3, robosuite, and a real Franka Research 3 platform show that \method improves task success under matched numbers of demonstrations and training strategies, with larger gains on tasks involving localized contact and alignment errors.

\end{abstract}

\section{Introduction}

\begin{figure}[!t]
    \centering
    \includegraphics[width=0.92\columnwidth]{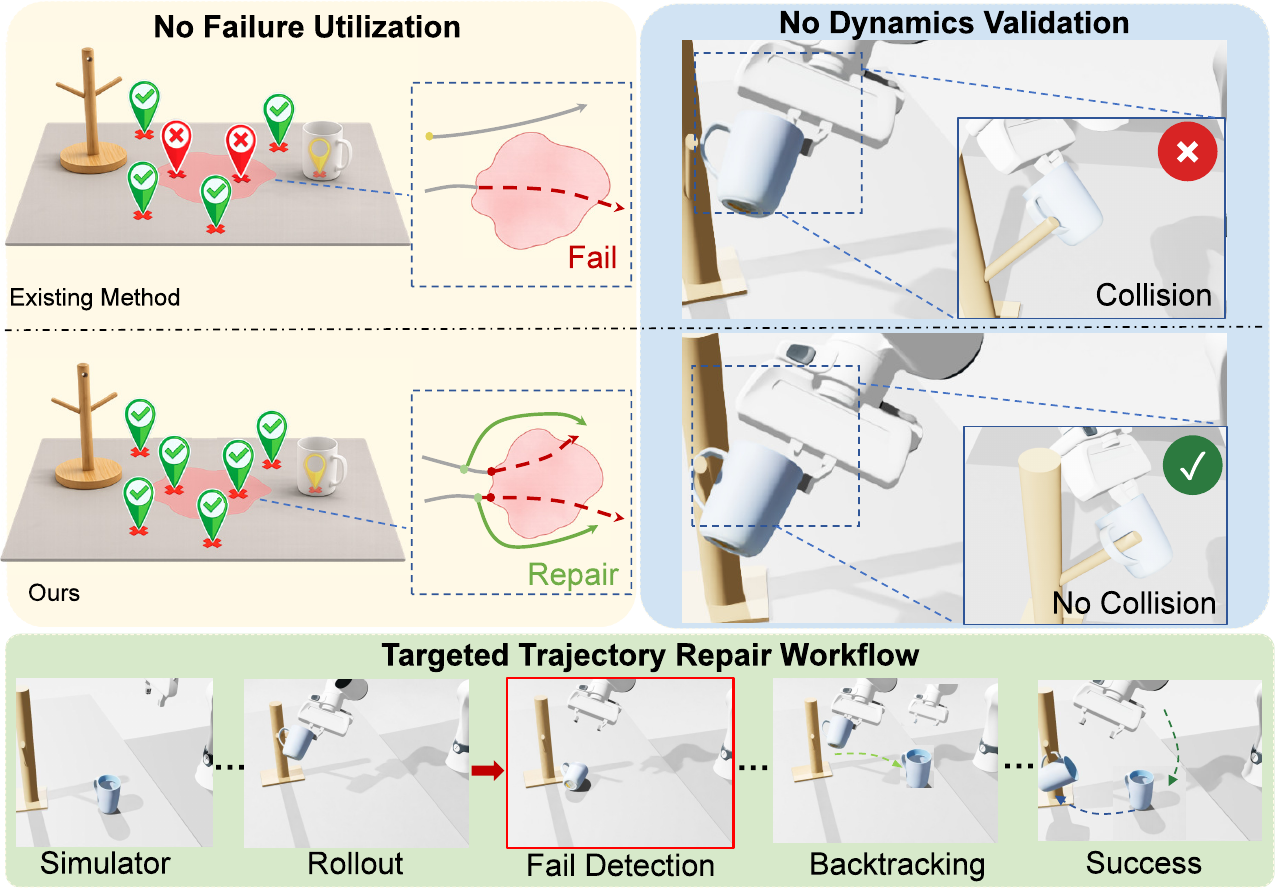}
    \caption{Motivation of Targeted Trajectory Repair. Existing augmentation either does not utilize failure information or lacks validation under contact dynamics. TTR localizes failures exposed in simulation and generates successful repair suffixes from recoverable states.}
    \label{fig:motivation}
\end{figure}

Imitation learning has become a widely adopted paradigm for robotic manipulation, allowing robots to acquire complex visuomotor skills directly from expert demonstrations. Recent advances in behavioral cloning, diffusion-based policies, 3D visuomotor policies, and vision-language-action models have substantially improved policy performance across diverse manipulation tasks~\citep{levine2016end,chi2023diffusion_policy,ze20243d,zitkovich2023rt2}. These advances still rely heavily on large-scale, diverse, and high-quality demonstration datasets, whose collection requires considerable human effort and physical execution time. Demonstration augmentation provides a practical way to reduce this cost by adapting a small set of successful demonstrations to new object configurations, scenes, or observation conditions.

Demonstration augmentation generally reuses the motion and interaction structure contained in successful source demonstrations to generate additional training trajectories. As illustrated in Figure~\ref{fig:motivation}, existing approaches fall into two categories with distinct limitations. First, execution-based methods such as MimicGen~\citep{mandlekar2023mimicgen} transform source demonstration segments for a new scene and execute the resulting trajectory in the target environment, retaining only successful executions as generated demonstrations. Failed candidates are discarded after execution, wasting rollout effort and incurring substantial execution cost. The use of rigid transformations and segment composition also preserves much of the behavioral structure of the source demonstrations, limiting trajectory diversity. Second, fully synthetic methods such as DemoGen~\citep{xue2025demogen} generate robot motions through motion planning and synthesize the corresponding actions and visual observations using geometric transformations and single-view point cloud editing. Although this avoids repeated environment rollouts, the generated demonstrations are not validated under the target dynamics. Geometric feasibility cannot fully capture contact dynamics, friction, and execution errors, and single-view point cloud editing may retain information from the source view after object transformation, causing visual mismatch between synthetic and real observations.

A common limitation of existing demonstration augmentation methods is that they primarily improve spatial generalization by transferring complete successful trajectories across different object poses or scene configurations. Since augmentation is applied to the entire trajectory, additional supervision is distributed across all task phases following the structure of the source demonstrations. Task phases that are already learned well continue to receive similar training data, while weak phases receive no additional emphasis and therefore achieve only limited improvement. This motivates our central insight that failures exposed by an initially trained policy can be used to localize where the policy performs poorly and guide targeted demonstration augmentation. By generating successful repairs around these phases, the added supervision can be concentrated where it is most needed, thereby improving policy performance in failure-prone parts of the task.

We propose \textbf{Targeted Trajectory Repair} (\method), a failure-aware demonstration augmentation framework that turns policy failures into localized repair supervision. Starting from a small set of successful demonstrations, \method trains an initial policy with whole-trajectory augmentation and rolls it out in a task-matched physics simulator to reveal unreliable phases. A learnable Score Policy localizes where each failed rollout first departs from successful behavior. A selector then backtracks to a recoverable repair-start state, and a motion planner generates a task-completing repair suffix from that state. Failed repairs are discarded, while successful repairs are combined with the original and augmented demonstrations for weighted retraining. The retrained policy is deployed directly on the real robot. Experiments in ManiSkill3, robosuite, and on a Franka FR3 platform show that \method improves task success under matched numbers of demonstrations and training strategies, especially for localized contact or alignment failures. We make three contributions:
\begin{itemize}
    \item We introduce \method, a failure-aware demonstration augmentation framework that uses policy failures exposed in task-matched simulation to guide localized repair data generation from limited real-world demonstrations.
    \item We develop a targeted repair pipeline in task-matched simulation environments. A success-calibrated Score Policy localizes failure states, a selector chooses recoverable repair-start states, and a motion planner generates successful repair suffixes. The retained repairs are combined with original and augmented demonstrations for weighted retraining.
    \item We evaluate \method on 18 manipulation tasks across ManiSkill3, robosuite, and a real Franka FR3 platform. Under matched numbers of demonstrations and training strategies, \method improves task success across the primary evaluation settings, while ablations and failure state visualizations validate its main components.
\end{itemize}
\section{Related Work}

\textbf{Demonstration Augmentation for Robot Imitation Learning.} Demonstration augmentation reduces data collection costs by transforming a small set of successful demonstrations into additional training trajectories~\citep{mandlekar2022matters}. Execution-based systems such as MimicGen decompose demonstrations into object-centric segments, retarget these segments to new object configurations, and execute the composed trajectories to retain successful demonstrations~\citep{mandlekar2023mimicgen}. SkillMimicGen and DexMimicGen extend this idea to reusable skill libraries and bimanual dexterous manipulation~\citep{garrett2025skillmimicgen,jiang2025dexmimicgen}. These methods preserve physical execution and success filtering, but they also preserve much of the source trajectory structure, leaving failed candidates and weakness-exposing local states unused.

Other methods increase geometric or visual diversity without relying on full execution of every generated trajectory. CP-Gen preserves task-relevant keypoint constraints, RoCoDA applies counterfactual geometric and visual transformations, and RoboSplat edits 3D Gaussian reconstructions to synthesize visual demonstrations~\citep{lin2025cpgen,ameperosa2025rocoda,yang2025robosplat}. DemoGen further combines planning-based action generation with transformed 3D observations to produce complete observation--action demonstrations~\citep{xue2025demogen}. Such whole-trajectory augmentation expands spatial and visual coverage around successful source demonstrations, but it does not specifically cover the failure regions discovered after policy training. \method instead uses policy failures observed in task-matched physics simulation to identify weak task phases, generate executable repair suffixes, and add supervision where successful-source augmentation remains sparse.

\textbf{Failure Detection for Learned Robot Policies.} Runtime failure detection estimates policy reliability from uncertainty, consistency, progress, or out-of-distribution signals~\citep{hendrycks2017baseline,lakshminarayanan2017deepensembles,lee2018simple,yuhas2021embedded}. Robot-specific monitors include FIRE for intervention burden reduction, FAIL-Detect for success-calibrated detection without failure data, Sentinel for consistency and progress monitoring of generative policies, and runtime failure prediction for generative robot policies~\citep{ablett2020fire,xu2025faildetect,agia2024sentinel,romer2025fiper}. Existing failure monitors mainly support warning, termination, or intervention, leaving a gap between failure detection and corrective data generation. \method closes this gap by selecting an earlier recoverable state from the localized failure and generating an executable repair suffix for retraining.

\textbf{Corrective and Interactive Imitation Learning.} Corrective and interactive imitation learning addresses covariate shift by supervising learner-visited states~\citep{celemin2022interactive}. DAgger, SafeDAgger-style querying, DART, EnsembleDAgger, HG-DAgger, LazyDAgger, ThriftyDAgger, and Fleet-DAgger use expert labels, injected noise, uncertainty, human gating, or risk-aware query selection~\citep{ross2011dagger,zhang2017query,laskey2017dart,menda2019ensembledagger,kelly2019hgdagger,hoque2021lazydagger,hoque2022thriftydagger,hoque2023fleetdagger}. TIPS, Sirius, learning from interventions, human-in-the-loop task-and-motion planning, IntervenGen, CCIL, Diffusion Meets DAgger, and JUICER further collect or synthesize corrective supervision around interventions, bottleneck regions, or off-demonstration states~\citep{jauhri2021tips,liu2023sirius,spencer2020interventions,mandlekar2023human,hoque2024intervengen,ke2024ccil,zhang2024dmd,ankile2024juicer}. Many corrective imitation learning methods depend on repeated expert queries or deployment-time interventions, while learner-generated trajectories may contain actions unsuitable for imitation. \method instead uses failed rollouts only to locate missing supervision and retains task-completing planner-generated repair suffixes for offline retraining, avoiding the failed actions themselves.

\section{Targeted Trajectory Repair}
\label{sec:method}

\begin{figure}[!t]
    \centering
    \includegraphics[width=\columnwidth]{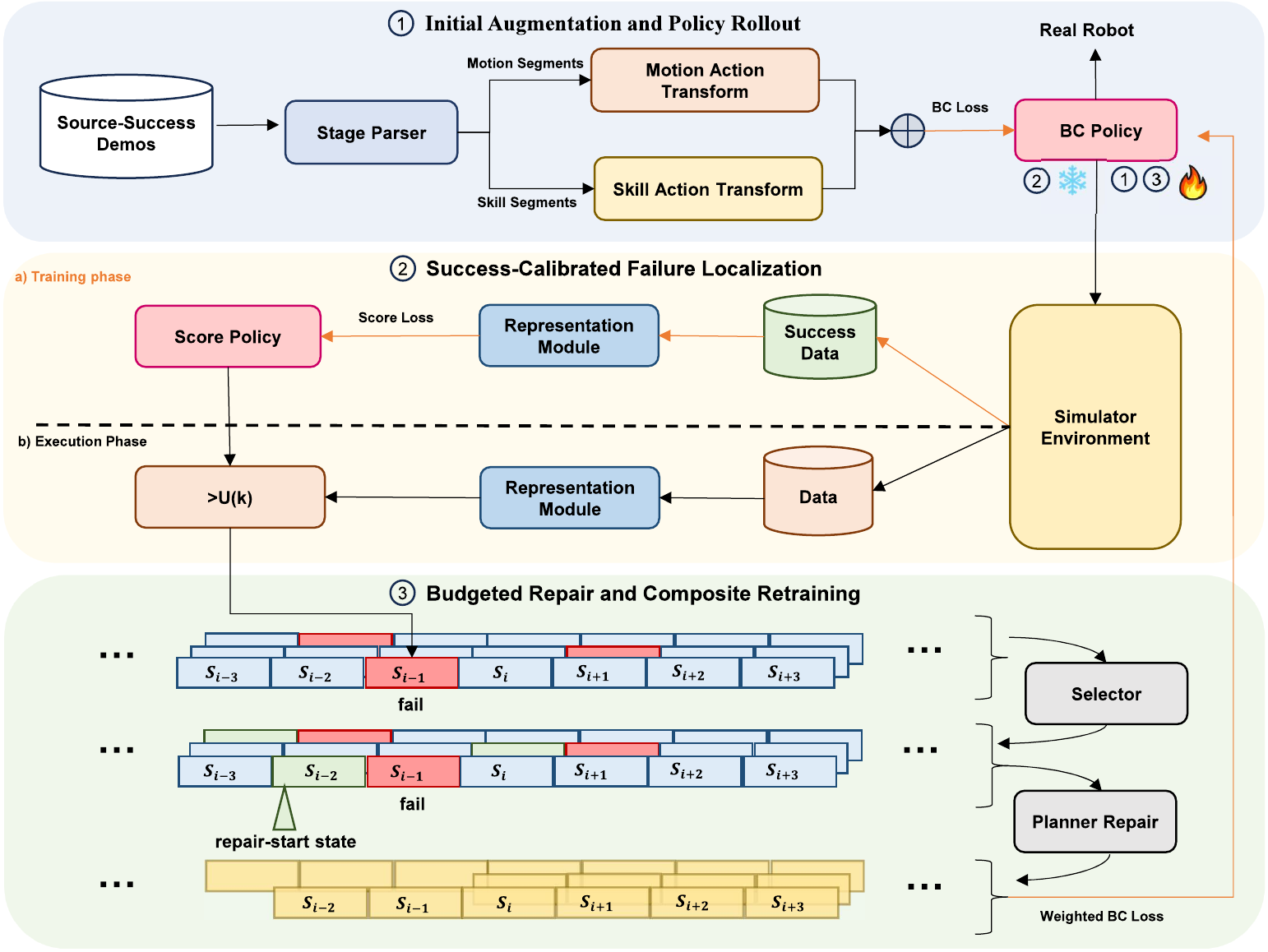}
    \caption{Overview of the \method framework. \method consists of initial augmentation and policy rollout, success-calibrated failure localization, and targeted repair with weighted retraining.}
    \label{fig:ttr_overview}
\end{figure}

\method follows the three-stage workflow summarized in Fig.\@~\ref{fig:ttr_overview}. The first stage, Initial Augmentation and Policy Rollout, expands successful source demonstrations into whole-trajectory augmentations, trains an initial policy, and rolls it out to expose policy failures. The second stage, Success-Calibrated Failure Localization, trains a Score Policy from successful data using the Representation Module and applies it during execution to localize failure phases. The third stage, Targeted Repair and Weighted Retraining, uses a selector to choose representative failures and repair-start states, produces successful planner repairs, and retrains the policy with a weighted imitation objective.

\subsection{Initial Augmentation and Policy Rollout}

\method first trains an initial policy from source demonstrations and whole-trajectory augmentations. Let $\Dsrc=\{\traj_i^{\mathrm{src}}\}_{i=1}^{N}$, where $\traj_i$ contains observations and actions. Each source trajectory starts from object poses $c_0=\{T_0^{O_1},\ldots,T_0^{O_K}\}$. Given target poses $c'_0=\{T_0^{{O_1}'},\ldots,T_0^{{O_K}'}\}$, we compute
\begin{equation}
\label{eq:object-transform}
    \Delta T^{O_k}=(T_0^{O_k})^{-1}T_0^{{O_k}'},
    \qquad k=1,\ldots,K.
\end{equation}

We split each source trajectory into free-space motion segments $\tau_k^{\mathrm{m}}$ and object-interaction skill segments $\tau_k^{\mathrm{s}}$. Let $A^{\mathrm{EE}}[\tau]$ denote the end-effector pose-command sequence over segment $\tau$, and let hatted variables denote generated quantities under $c'_0$. Skill segments preserve the local end-effector--object relation, so we apply each object's motion to its skill commands.

\begin{equation}
\label{eq:skill-transform}
    \hat{A}^{\mathrm{EE}}[\tau_k^{\mathrm{s}}]
    =
    A^{\mathrm{EE}}[\tau_k^{\mathrm{s}}]\Delta T^{O_k}.
\end{equation}
For a free-space motion segment $\tau_k^{\mathrm{m}}$, we connect neighboring transformed skill segments by planning between their boundary end-effector poses.
\begin{equation}
\label{eq:motion-plan-augmentation}
    \hat{A}^{\mathrm{EE}}[\tau_k^{\mathrm{m}}]
    =
    \operatorname{Plan}\!\left(
    \hat{A}^{\mathrm{EE}}[\tau_{k-1}^{\mathrm{s}}][-1],
    \hat{A}^{\mathrm{EE}}[\tau_k^{\mathrm{s}}][0]
    \right).
\end{equation}
Here $\operatorname{Plan}(\cdot,\cdot)$ connects two boundary poses with a collision-free or linearly interpolated motion~\citep{kuffner2000rrt}. Applying the same configuration transforms to observations yields augmented trajectories $\Daug=\{\hat{\traj}_{i,j}\}_{i,j}$ in the source format for observations and actions.

We train the initial policy on the original and augmented successful demonstrations.
\begin{equation}
\label{eq:initial-policy-training}
    \theta_0
    =
    \argmin_{\theta}
    \sum_{\traj\in \Dsrc\cup\Daug}
    \sum_{t}
    \ell\!\left(\pi_{\theta}(o_{\traj,t}),a_{\traj,t}\right).
\end{equation}
Here $\ell$ is the standard imitation objective of the chosen learner; its architecture and training interface are unchanged.

For each task, we construct a task-matched simulation environment from the task instruction and workspace description. A vision-language model parses the inputs into a structured scene graph, retrieves matching assets, and samples valid 6-DoF object poses while rejecting colliding or unreachable configurations. The resulting environment is used for policy rollout, failure localization, and planner-generated repair. We execute $\pi_{\theta_0}$ under the evaluation randomization to obtain $\Droll=\{\traj_i^{\mathrm{roll}}\sim\pi_{\theta_0}\}$. The terminal predicate
$y(\traj_i^{\mathrm{roll}})=g_{\mathrm{task}}(o_{i,T_i})$ partitions rollouts into $\Dsucc^{\mathrm{roll}}$ and $\Dfail$. The failed rollouts provide the states used by failure localization and targeted repair.

\subsection{Success-Calibrated Failure Localization}

The Score Policy localizes the failure state in each failed rollout. It is calibrated only from successful executions and evaluated once per policy decision chunk, so no annotated failure library is needed to decide where a rollout begins to deviate. Because policy actions are executed at action-step resolution, the score index $k$ is converted to an action-level repair boundary $n$. With a fixed action horizon $H_a$, this conversion is $n=\rho_i(k)=kH_a$. This mapping identifies the rollout state used to choose a repair-start state.

\begin{figure}[!t]
    \centering
    \includegraphics[width=\columnwidth]{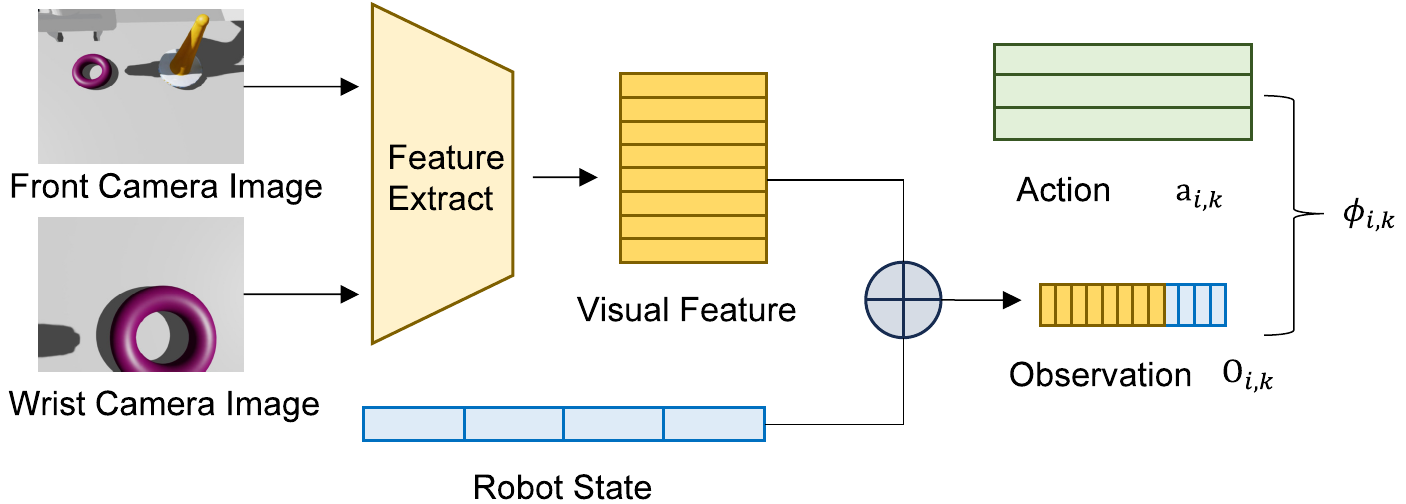}
    \caption{Representation Module for the Score Policy. Front-view and wrist-view observations, robot proprioception, and action context are encoded and fused into the compact representation $\varphi_{i,k}$ used for failure localization.}
    \label{fig:represent-module}
\end{figure}

Before scoring, the Representation Module builds $\varphi_{i,k}$ for each decision chunk from the current camera observations, robot proprioception, and action context, as illustrated in Figure~\ref{fig:represent-module}. This keeps localization tied to the policy interface over observations and actions.

\method learns the localization score from successful rollouts only. For each successful rollout and score step $k$, the Representation Module produces $\varphi_{i,k}$ from the information available at the beginning of the decision chunk. We fit a lightweight flow-matching model $f_{\psi}$ using only successful features. With $\epsilon\sim\mathcal{N}(0,I)$ and $s\sim\mathrm{Unif}(0,1)$, the model predicts the direction from an interpolated success feature to the sampled noise.
\begin{equation}
\label{eq:localizer-flow-fit}
    \begin{gathered}[b]
    \tilde{\varphi}_{i,k}(s)=\varphi_{i,k}+s(\epsilon-\varphi_{i,k}),
    \qquad
    v_{i,k}=\epsilon-\varphi_{i,k},\\[-0.2ex]
    \psi^{\star}
    =
    \operatorname{arg\,min}_{\psi}\,
    \E_{\varphi_{i,k},\epsilon,s}
    \left\|
    f_{\psi}(\tilde{\varphi}_{i,k}(s),s)-v_{i,k}
    \right\|_2^2 .
    \end{gathered}
\end{equation}
At localization time, a rollout feature is mapped to a one-step latent feature
\begin{equation}
\label{eq:localizer-latent}
    Z_{i,k}=\varphi_{i,k}+f_{\psi^{\star}}(\varphi_{i,k},0).
\end{equation}
For features drawn from successful behavior, this mapped feature tends to have low calibrated energy within each task phase. Contact slips, misalignments, and other local contact errors tend to increase this energy. We therefore use
\begin{equation}
\label{eq:localization-score}
    S_i(k)=\frac{1}{2}\|Z_{i,k}\|_2^2,
\end{equation}
as a latent Gaussian energy-based anomaly score. After training the Score Policy, we use the resulting score sequences from a disjoint set of successful rollouts to construct a time-varying detection boundary. These successful score sequences are divided into a fit set $\mathcal{C}_{\mathrm{fit}}$ and a held-out calibration set $\mathcal{C}_{\mathrm{cal}}$. The fit set estimates the mean successful score and its phase-dependent variation.
\begin{equation}
\label{eq:cp-center-modulation}
    \begin{aligned}
    \mu(k)&=\frac{1}{|\mathcal{C}_{\mathrm{fit}}|}
    \sum_{j\in\mathcal{C}_{\mathrm{fit}}}S_j(k),\\
    m(k)&=\max_{j\in\mathcal{C}_{\mathrm{fit}}^{\beta}}
    |S_j(k)-\mu(k)|+\epsilon_m.
    \end{aligned}
\end{equation}
where $D_j=\max_k|S_j(k)-\mu(k)|$, $\mathcal{C}_{\mathrm{fit}}^{\beta}$ keeps the $(1-\beta)$ fraction of fit trajectories with the smallest $D_j$, $\beta$ is independent of conformal miscoverage $\alpha$, and $\epsilon_m>0$ ensures numerical stability. For each held-out trajectory in the calibration set, we measure its largest normalized deviation from the successful score profile:
\begin{equation}
\label{eq:cp-nonconformity}
    R_j=\max_k \frac{|S_j(k)-\mu(k)|}{m(k)},\qquad j\in\mathcal{C}_{\mathrm{cal}}.
\end{equation}
We choose $q_{\alpha}$ as the empirical quantile of $\{R_j\}_{j\in\mathcal{C}_{\mathrm{cal}}}$ at rank $\lceil(|\mathcal{C}_{\mathrm{cal}}|+1)(1-\alpha)\rceil$ and construct the time-varying upper boundary
\begin{equation}
\label{eq:cp-upper-band}
    U(k)=\mu(k)+q_{\alpha}m(k).
\end{equation}
Although the calibration score uses absolute deviations to capture successful score variation, detection uses only the upper boundary because unusually high latent energy indicates departure from successful behavior. Thus $\alpha$ controls a trajectory-level functional band for successful score sequences, rather than a pointwise threshold at each time step. Failed rollouts with no band crossing, $S_i(k)\leq U(k)$ for all $k$, are excluded from the repair pool. For a rollout that crosses the band, \method records the localized failure point.
\begin{equation}
\label{eq:localized-failure-point}
    k_{f,i}=\min\{k\mid S_i(k)>U(k)\}.
\end{equation}
This failure point supplies the temporal reference for repair.

\subsection{Targeted Repair and Weighted Retraining}

Repair-start selection searches a backward window ending at the localized failure point. This avoids starting from a state that is too late to recover while limiting replay of behavior the policy already handled. The candidate window contains snapshots whose temporal offset from the failure point is less than $B$:
\begin{equation}
\label{eq:repair-window}
\mathcal{W}_i=\{k\mid 0\le k\le k_{f,i},\; k_{f,i}-k<B\}.
\end{equation}
For each candidate $k\in\mathcal{W}_i$, let $d_{i,k}^{o}$ and $d_{i,k}^{a}$ be its observation- and action-space distances to the nearest successful demonstration. \method uses a deterministic selector, rather than an additional learned model:
\begin{equation}
\label{eq:repair-start-selector}
    \begin{aligned}
    r_{i,k}&=d_{i,k}^{o}+\tfrac{1}{2}d_{i,k}^{a},
    \qquad k\in\mathcal{W}_i,\\
    k_{r,i}&=
    \argmax_{k\in\mathcal{W}_i}
    \bigl[r_{i,k}+\lambda(k_{f,i}-k)\bigr].
    \end{aligned}
\end{equation}
The selector score $r_{i,k}$ in the final line is max-normalized within each rollout, and $\lambda>0$ is fixed. This rule trades off larger local divergence with a slightly earlier repair start. Ties are resolved toward the later snapshot to reduce replay. If planning fails, \method retries from earlier snapshots at a fixed spacing for at most $R$ attempts. This within-rollout score decides only where repair begins; the repair-budget score below decides which localized failures receive planner calls.

Because planner calls are limited, \method repairs a ranked subset of localized failures. A useful repair target represents a recurrent failure mode, remains close to successful behavior in the same task phase, and occurs in a stage where local errors decide task success. For each eligible failure $i$, let $x_i$ be the environment-specific vector of its localized failure state and let $q_i$ be its inferred task stage. Let $\mathcal{F}=\{x_j\}$ be all eligible localized failure vectors and let $\mathcal{S}_{q_i}$ be the set of successful state vectors assigned to the same stage $q_i$. \method first computes two interpretable quantities. The failure-density term $d_i$ is a Gaussian-kernel estimate of how many localized failures cluster near $x_i$, so recurrent failure modes are prioritized. The success-proximity term $p_i$ is the inverse distance from $x_i$ to the nearest successful state in the same stage, so states closer to known successful behavior are treated as more repairable.
\begin{equation}
\label{eq:repair-value-components}
    \begin{aligned}
    d_i&=\frac{1}{|\mathcal{F}|}\sum_{x_j\in\mathcal{F}}
    \exp\!\left[-\frac{1}{2}\left(\frac{\|x_i-x_j\|_2}{h_d}\right)^2\right],\\
    p_i&=\frac{1}{\min_{z\in\mathcal{S}_{q_i}}\|x_i-z\|_2+\epsilon_p},
    \end{aligned}
\end{equation}

\begin{table*}[!t]
\centering
\footnotesize
\setlength{\tabcolsep}{0pt}
\renewcommand{\arraystretch}{0.90}
\begingroup
\medmuskip=0mu
\begin{tabular*}{\textwidth}{@{\extracolsep{\fill}}l*{6}{c@{\hspace{0.30em}}c}@{}}
\toprule
\multicolumn{13}{c}{ManiSkill3} \\
\midrule
\multirow{2}{*}{Method} &
\multicolumn{2}{c}{\textsc{StackCube}} &
\multicolumn{2}{c}{\textsc{PullCube}} &
\multicolumn{2}{c}{\textsc{PickCube}} &
\multicolumn{2}{c}{\textsc{PushCube}} &
\multicolumn{2}{c}{\textsc{PokeCube}} &
\multicolumn{2}{c}{\textsc{PushT}} \\
\cmidrule(lr){2-3}\cmidrule(lr){4-5}\cmidrule(lr){6-7}\cmidrule(lr){8-9}\cmidrule(lr){10-11}\cmidrule(l){12-13}
& State & Image & State & Image & State & Image & State & Image & State & Image & State & Image \\
\midrule
Source & $34.3{\pm}3.8$ & $19.0{\pm}3.0$ & $19.0{\pm}4.4$ & $8.3{\pm}2.1$ & $24.3{\pm}2.1$ & $11.7{\pm}3.1$ & $37.3{\pm}4.5$ & $13.0{\pm}2.6$ & $9.7{\pm}2.5$ & $3.7{\pm}2.1$ & $5.7{\pm}3.1$ & $3.3{\pm}1.5$ \\
MG & $81.3{\pm}2.1$ & $52.3{\pm}2.5$ & $48.0{\pm}2.6$ & $38.0{\pm}2.6$ & $91.0{\pm}1.7$ & $68.0{\pm}3.0$ & $86.3{\pm}2.1$ & $36.0{\pm}3.5$ & $35.0{\pm}2.6$ & $29.3{\pm}2.1$ & $28.0{\pm}2.6$ & $8.3{\pm}2.1$ \\
DG & $85.0{\pm}2.0$ & $58.0{\pm}2.6$ & $45.7{\pm}2.9$ & $35.3{\pm}2.9$ & $95.0{\pm}1.7$ & $73.0{\pm}2.6$ & $84.0{\pm}2.0$ & $39.0{\pm}2.6$ & $38.3{\pm}2.1$ & $28.0{\pm}2.0$ & $32.3{\pm}2.5$ & $11.0{\pm}2.0$ \\
\textbf{\method} & $\mathbf{91.0}{\pm}1.7$ & $\mathbf{72.3}{\pm}2.1$ & $\mathbf{59.0}{\pm}1.7$ & $\mathbf{50.3}{\pm}2.1$ & $\mathbf{98.7}{\pm}1.2$ & $\mathbf{86.0}{\pm}2.0$ & $\mathbf{93.0}{\pm}1.7$ & $\mathbf{48.3}{\pm}2.5$ & $\mathbf{45.0}{\pm}2.0$ & $\mathbf{42.0}{\pm}2.0$ & $\mathbf{47.0}{\pm}2.6$ & $\mathbf{26.0}{\pm}2.0$ \\
\midrule
\multicolumn{13}{c}{robosuite} \\
\midrule
\multirow{2}{*}{Method} &
\multicolumn{2}{c}{\textsc{Square}} &
\multicolumn{2}{c}{\textsc{Stack}} &
\multicolumn{2}{c}{\textsc{Threading}} &
\multicolumn{2}{c}{\textsc{Coffee}} &
\multicolumn{2}{c}{\textsc{Hammer Cleanup}} &
\multicolumn{2}{c}{\textsc{Kitchen}} \\
\cmidrule(lr){2-3}\cmidrule(lr){4-5}\cmidrule(lr){6-7}\cmidrule(lr){8-9}\cmidrule(lr){10-11}\cmidrule(l){12-13}
& State & Image & State & Image & State & Image & State & Image & State & Image & State & Image \\
\midrule
Source & $17.7{\pm}2.5$ & $9.3{\pm}3.1$ & $38.0{\pm}3.6$ & $24.3{\pm}3.1$ & $8.3{\pm}3.1$ & $3.7{\pm}1.5$ & $42.7{\pm}3.5$ & $29.0{\pm}4.0$ & $63.3{\pm}4.0$ & $44.0{\pm}3.6$ & $41.3{\pm}4.0$ & $30.0{\pm}3.6$ \\
MG & $81.7{\pm}3.8$ & $67.7{\pm}2.5$ & $98.7{\pm}1.2$ & $98.0{\pm}2.0$ & $76.0{\pm}4.4$ & $69.7{\pm}3.1$ & $96.3{\pm}1.5$ & $94.0{\pm}1.7$ & $69.7{\pm}2.9$ & $55.7{\pm}3.5$ & $80.0{\pm}4.4$ & $72.3{\pm}3.2$ \\
DG & $76.3{\pm}4.5$ & $64.0{\pm}3.6$ & $98.3{\pm}1.5$ & $95.7{\pm}2.1$ & $69.7{\pm}4.6$ & $63.3{\pm}2.3$ & $91.0{\pm}3.0$ & $88.3{\pm}2.1$ & $76.3{\pm}4.0$ & $62.0{\pm}4.6$ & $86.3{\pm}3.8$ & $77.7{\pm}2.9$ \\
\textbf{\method} & $\mathbf{88.0}{\pm}3.5$ & $\mathbf{73.7}{\pm}3.2$ & $\mathbf{99.3}{\pm}0.6$ & $\mathbf{99.0}{\pm}1.0$ & $\mathbf{84.3}{\pm}4.2$ & $\mathbf{78.0}{\pm}3.6$ & $\mathbf{98.0}{\pm}1.7$ & $\mathbf{96.7}{\pm}2.5$ & $\mathbf{83.7}{\pm}4.0$ & $\mathbf{70.3}{\pm}2.3$ & $\mathbf{92.3}{\pm}3.1$ & $\mathbf{85.0}{\pm}2.6$ \\
\bottomrule
\end{tabular*}
\endgroup
\renewcommand{\arraystretch}{1.0}
\caption{Simulation results. Success rates (\%) under state and image observations. \method achieves the highest success rate on all 12 tasks under both observation settings, outperforming Source, MimicGen (MG), and DemoGen (DG).}
\label{tab:simulation-results}
\end{table*}
where $h_d$ is the Gaussian-kernel bandwidth and $\epsilon_p$ is a small positive stabilizing constant. The value $h_d$ controls the neighborhood scale of the density estimate, while $\epsilon_p$ prevents a singular score at zero distance. If no same-stage success state is available, $p_i$ is set to zero. The stage prior $\omega(q_i)$ assigns larger weights to contact-sensitive phases and smaller weights to broad approach phases. \method then assigns the repair value
\begin{equation}
\label{eq:repair-value}
    u_i=d_i\,p_i\,\omega(q_i).
\end{equation}
The selected repair set $\mathcal{A}^{\star}$ contains the top $K_{\mathrm{rep}}$ failures ranked by $u_i$, so repair is focused on localized failures that are both common enough to matter and close enough to successful behavior.

For each selected failure, the planner~\citep{kuffner2000rrt,garrett2020pddlstream} is initialized from the selected repair-start state and asked to produce a successful continuation. Let $k_{r,i}$ denote the repair-start index from which the planner finally succeeds for failure $i$. The corresponding action-level boundary is $n_{r,i}=\rho_i(k_{r,i})$, and the accepted planner suffix is denoted by $\xi_i^\star$. \method stores this task-completing suffix as repair data and does not use the failed rollout prefix for retraining.

Only planner suffixes that reach the task success predicate enter $\Drep$. Failed continuations and unsuccessful planner attempts are discarded. The final training set is $\Dtrain=\Dsrc\cup\Daug\cup\Drep$. Original and whole-trajectory augmented demonstrations keep base weight, as do repair steps before the matched divergence. For each repair suffix $\traj\in\Drep$, let $\delta(\traj)$ denote its matched divergence step. We assign
\begin{equation}
\label{eq:step-weight}
w_{\traj,n}=
\begin{cases}
1+\lambda_w\gamma_w^{\,n-\delta(\traj)},
& \traj\in\Drep,\ n\ge\delta(\traj),\\
1, & \text{otherwise}.
\end{cases}
\end{equation}
where $\lambda_w$ controls the repair boost and $\gamma_w\in(0,1)$ controls its temporal decay. The downstream learner is otherwise unchanged. \method writes per-step sample weights and retrains with the weighted imitation objective
\begin{equation}
\label{eq:ttr_loss}
    \mathcal{L}_{\mathrm{TTR}}(\theta)=
    \sum_{\traj\in\Dtrain}\sum_{n}
    w_{\traj,n}\,
    \ell\!\left(\pi_\theta(o_{\traj,n}),a_{\traj,n}\right).
\end{equation}

\section{Experiments}
\label{sec:experiments}

Our experiments examine three questions: whether \method improves task success with the same number of demonstrations and the same training strategy, under which conditions targeted repair provides substantial or limited gains, and which design choices contribute most to its performance.

\subsection{Simulation Experiments}

\paragraph{Experiment Settings.}
We evaluate \method on ManiSkill3 and robosuite~\citep{tao2024maniskill3,zhu2020robosuite}, using six tasks from each environment and $10$ source demonstrations per task. Under matched numbers of generated demonstrations, ManiSkill3 expands $10$ demonstrations to $100$, while robosuite expands them to $1000$ under the D1 setting. ManiSkill3 and robosuite use their provided DP and BC-RNN learners, respectively; \method is compared with MimicGen (MG) and DemoGen (DG) under the same training-trajectory counts and is not tied to a specific imitation learner. We report state- and image-observation results averaged over three random seeds, with $100$ evaluation episodes per seed.

\begin{table*}[!t]
\centering
\small
\setlength{\tabcolsep}{3.0pt}
\renewcommand{\arraystretch}{0.90}
\begin{tabular*}{\textwidth}{@{\extracolsep{\fill}}lcccccc@{}}
\toprule
\multicolumn{7}{c}{ManiSkill3} \\
\midrule
\textsc{Task} & \textsc{TTR} & Success Rollouts & Full Splice & w/o CP Calib & w/o selector & w/o weight \\
\midrule
\textsc{StackCube} & $\mathbf{91.0}{\pm}1.7$ & $79.7{\pm}3.1$ & $86.3{\pm}2.9$ & $80.7{\pm}3.2$ & $82.0{\pm}2.6$ & $86.7{\pm}2.3$ \\
\textsc{PickCube} & $\mathbf{98.7}{\pm}1.2$ & $94.3{\pm}3.8$ & $93.0{\pm}1.7$ & $92.0{\pm}4.4$ & $91.7{\pm}3.5$ & $95.7{\pm}2.5$ \\
\textsc{PushCube} & $\mathbf{93.0}{\pm}1.7$ & $87.0{\pm}3.6$ & $86.7{\pm}2.1$ & $84.7{\pm}4.2$ & $86.3{\pm}4.7$ & $89.3{\pm}3.1$ \\
\midrule
\multicolumn{7}{c}{robosuite} \\
\midrule
\textsc{Task} & \textsc{TTR} & Success Rollouts & Full Splice & w/o CP Calib & w/o selector & w/o weight \\
\midrule
\textsc{Square} & $\mathbf{88.0}{\pm}3.5$ & $79.0{\pm}4.6$ & $81.7{\pm}2.5$ & $78.3{\pm}3.8$ & $81.0{\pm}4.4$ & $83.7{\pm}3.5$ \\
\textsc{Stack} & $\mathbf{99.3}{\pm}0.6$ & $96.7{\pm}2.5$ & $94.7{\pm}2.1$ & $94.0{\pm}3.0$ & $94.3{\pm}2.1$ & $97.3{\pm}1.5$ \\
\textsc{Threading} & $\mathbf{84.3}{\pm}4.2$ & $79.7{\pm}2.5$ & $76.0{\pm}4.0$ & $77.3{\pm}3.8$ & $74.7{\pm}3.5$ & $78.7{\pm}3.1$ \\
\bottomrule
\end{tabular*}
\renewcommand{\arraystretch}{1.0}
\caption{Component ablations of \method. Success rates (\%). Removing CP calibration or the selector causes the largest performance drops, showing that reliable failure localization and recoverable repair-start selection are the most important components.}
\label{tab:ablation-components}
\end{table*}

\paragraph{Results analysis.}
Table~\ref{tab:simulation-results} compares \method with Source, MimicGen, and DemoGen under matched observation settings. Source performs substantially worse than all augmentation methods, showing the benefit of generated supervision. On ManiSkill3, \method outperforms the stronger baseline on all six tasks in both observation modalities. The average improvement is $12.8$ percentage points with image observations and $8.1$ points with state observations. The largest image-based improvement occurs on PushT, where \method gains $15.0$ points. On robosuite, \method exceeds the stronger baseline by an average of $5.0$ points with state observations and $5.6$ points with image observations. The gains are more pronounced on Threading and Hammer Cleanup, whose success depends on late-stage contact, and smaller on Stack, where baseline performance is already near saturation. These results show that repair contributes less when the existing demonstrations already cover most states encountered during evaluation.

\FloatBarrier

\begin{center}
\setcounter{figure}{3}
\includegraphics[width=0.88\columnwidth]{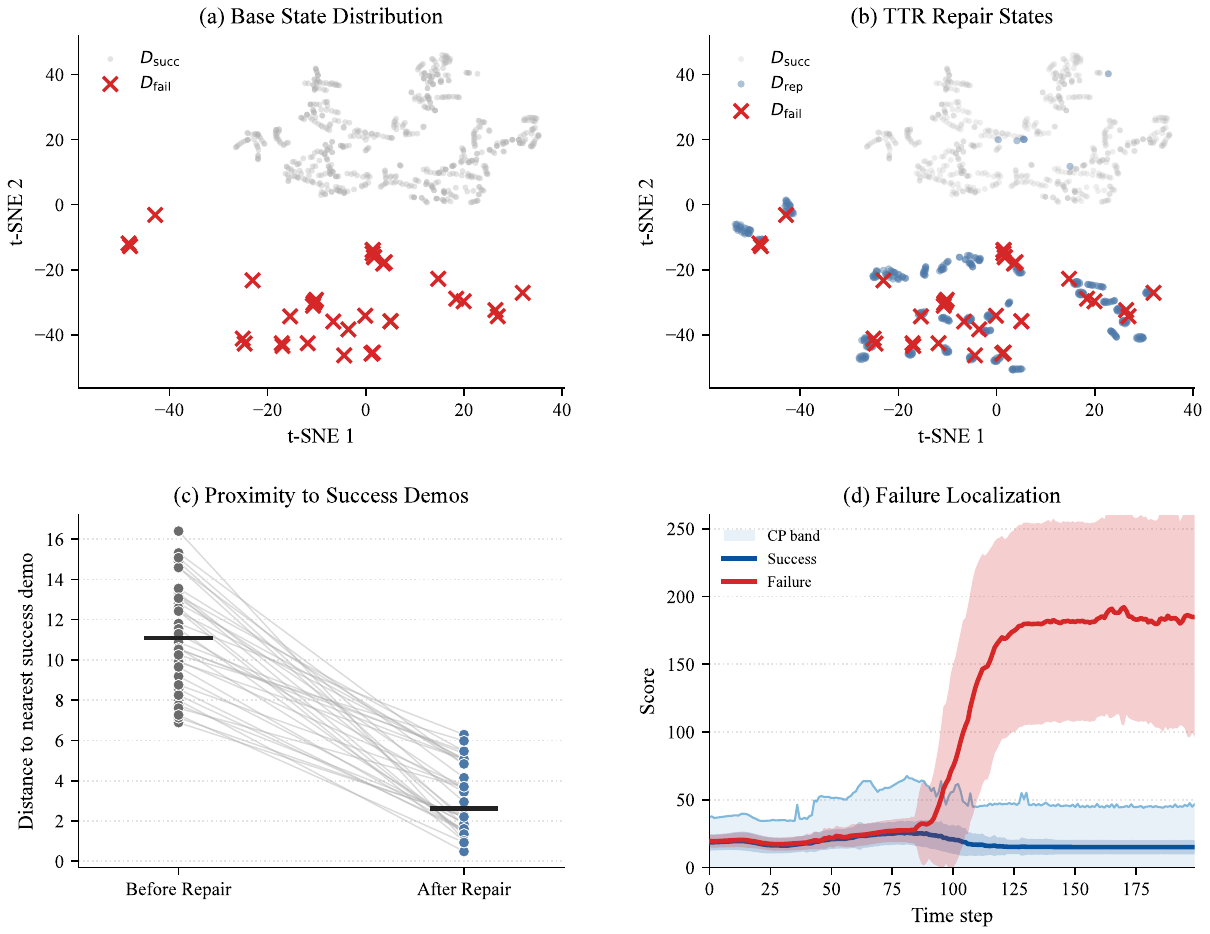}
\captionof{figure}{StackCube repair analysis. (a) Success and failure state distributions. (b) Accepted \method repair states. (c) Distance from localized failures to the nearest successful demonstration before and after repair. (d) Mean localization scores with standard-deviation bands and the calibrated boundary.}
\label{fig:repair-supervision-stackcube}
\end{center}

\paragraph{Ablation Analysis.}
Table~\ref{tab:ablation-components} examines three aspects of \method: the type of additional data, the repair localization components, and the use of repair data during retraining. Success Rollouts replaces planner-generated repair suffixes with successful policy rollouts under matched numbers of trajectories and transitions. Its consistently lower performance shows that the gains cannot be explained by adding more successful data alone. Full Splice concatenates the failed rollout prefix with the successful planner-generated repair suffix and uses the complete trajectory for retraining. It performs worse, especially on Threading, indicating that failed prefix actions can dilute the corrective supervision contained in the repair suffix. For repair localization, w/o CP Calib replaces the calibrated time-varying threshold with a fixed threshold, while w/o Selector removes repair-start selection and uses a fixed backtracking offset from the localized failure point. Both variants cause the largest average degradation, showing that effective repair requires reliable failure localization and a recoverable repair-start state. Finally, w/o Weight assigns uniform weights to all repair steps and causes a smaller but consistent drop, confirming that step-wise weighting helps.

\setcounter{figure}{4}
\begin{figure*}[!t]
    \centering
    \includegraphics[width=0.98\textwidth]{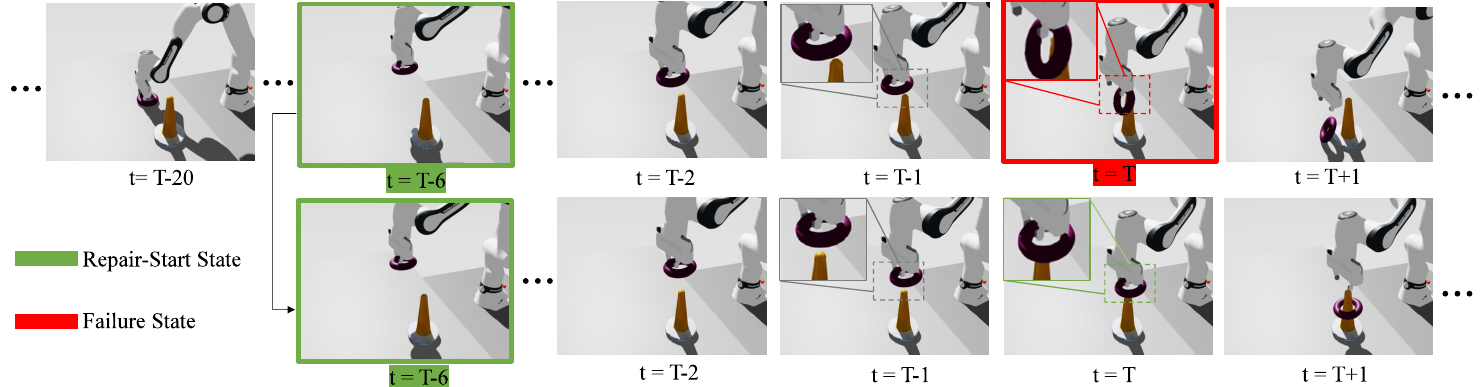}
    \caption{Repair visualization in the simulated Ring Placement task. The top row shows the failed rollout, where the localized failure state is marked in red. The bottom row starts from the selected repair-start state marked in green and shows the planner-generated continuation that successfully completes the task.}
    \label{fig:repair_visualization}
\end{figure*}
\setcounter{figure}{5}

\paragraph{Visualization Analysis.}
Figure~\ref{fig:repair-supervision-stackcube} analyzes how \method introduces repair supervision around failures exposed by the initial policy in the ManiSkill3 StackCube task. Panel (a) compares successful demonstration states with policy-visited failure states in the late-stage state space, where their separation indicates limited supervision near the states in which the policy fails. Panel (b) shows the accepted repair states generated for representative failures. These states cover the local neighborhoods of the selected failures and provide successful continuations from recoverable states toward task completion. Panel (c) measures the Euclidean distance from each localized failure state to the nearest successful demonstration in geometric state space. After the accepted repair states are added, these distances decrease substantially. The failure states remain unchanged, while successful repair data are placed closer to them, providing more direct supervision for corrective actions. Panel (d) reports the mean localization scores for successful and failed rollouts over time, with standard-deviation bands. Failed rollouts exhibit a clear score increase near the onset of abnormal execution, while successful rollouts remain lower and more stable.

\subsection{Real-World Experiments}

\begin{figure}[!t]
    \centering
    \includegraphics[width=\columnwidth]{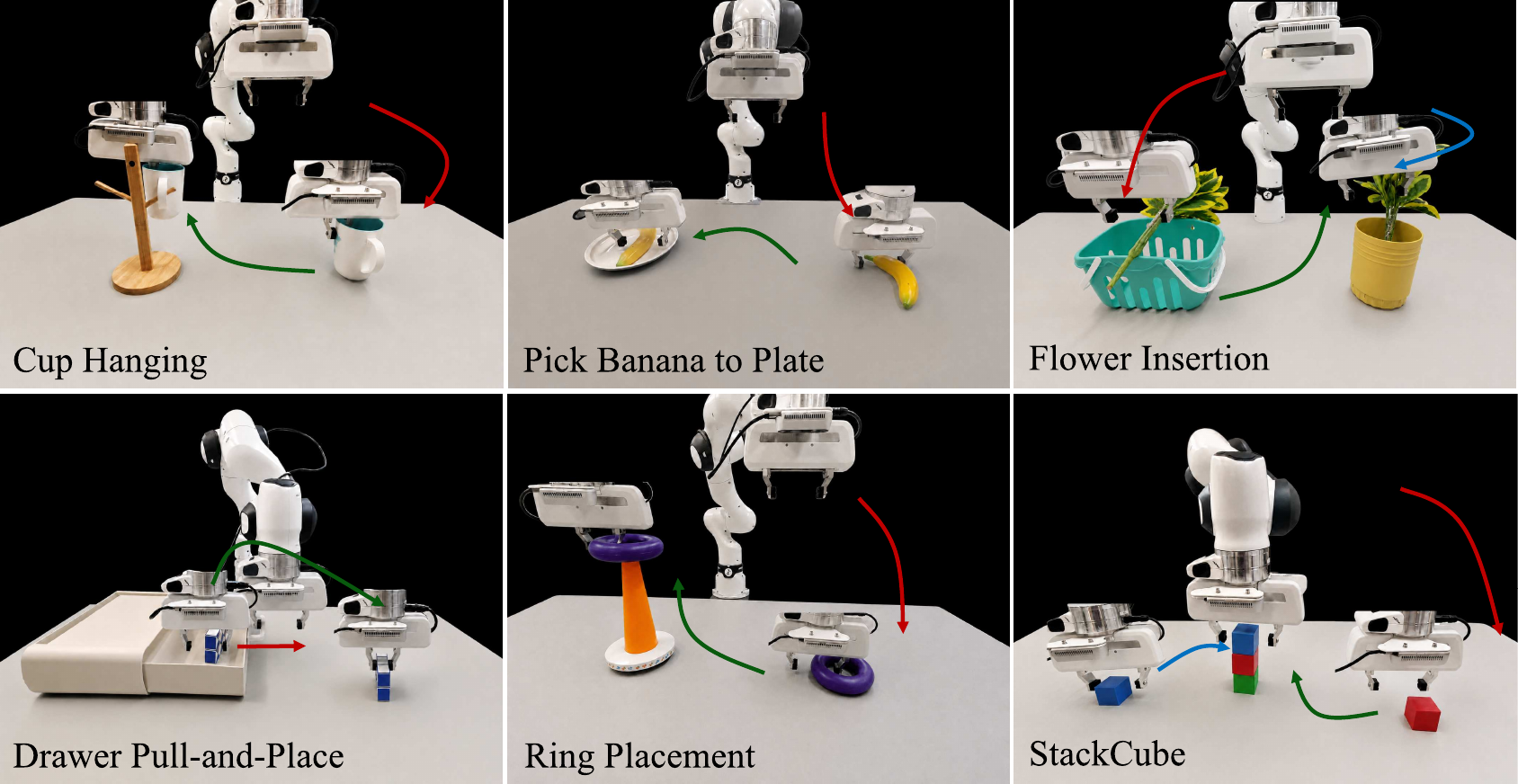}
    \caption{Tasks for real-world evaluation on spatial generalization. We evaluate six tabletop manipulation tasks on a real Franka FR3 platform, including Cup Hanging, Flower Insertion, StackCube, Pick Banana to Plate, Ring Placement, and Drawer Pull-and-Place.}
    \label{fig:real-world-tasks}
\end{figure}

\paragraph{Experiment Settings.}
We design six tabletop manipulation tasks shown in Figure~\ref{fig:real-world-tasks}, including Cup Hanging, Flower Insertion, StackCube, Pick Banana to Plate, Ring Placement, and Drawer Pull-and-Place. For each task, we construct a corresponding simulation environment in Isaac Sim for image-based data generation and train Diffusion Policy controllers using front-view and wrist-view RGB observations from two Intel RealSense D435 cameras, together with robot proprioception. We compare \method with MimicGen and DemoGen using the same real-world source demonstrations, the same number of generated demonstrations, and identical training settings, and then deploy the trained policies on a real 7-DoF Franka FR3 platform. Each task is evaluated at nine workspace positions arranged in a $3\times3$ grid with $5$ cm spacing. Each position is tested three times with small object or target perturbations, yielding $27$ physical trials per task. A trial is counted as successful only if the task-specific final object relation is completed without manual intervention.

\paragraph{Results analysis.}
Figure~\ref{fig:repair_visualization} further illustrates the repair process in the simulated Ring Placement task. The initial policy reaches the final interaction phase but deviates while aligning the ring with the target peg, leading to the localized failure state. \method selects an earlier recoverable snapshot and initializes the motion planner from this state. The generated repair suffix bypasses the failed continuation and successfully places the ring onto the target, converting the localized failure into task-completing supervision without retaining the failed actions. The selected repair-start state remains close to the failure while providing sufficient recovery margin for the planner. This local continuation preserves the successfully executed prefix and concentrates the added supervision on the alignment and placement steps that caused the failure.

The real-world results in Table~\ref{tab:real-baselines} show that \method improves the real-robot success rate on all six tasks. Three representative tasks illustrate the main trend. In Cup Hanging, the policy must align the cup handle with a narrow hook and complete a contact-rich settling motion. Small final pose errors can turn a successful approach into failure, so repair data near late-stage failure states provides useful supervision. In Drawer Pull-and-Place, the policy must transition from opening the drawer to placing the object inside it. Once the rollout reaches the drawer interaction, localized repair can convert late-stage failure states into successful continuations. Pick Banana to Plate has a more direct grasp, transfer, and place structure. Because grasp stability and plate-relative placement accuracy are less demanding, the gap between \method and the whole-trajectory generation baselines is smaller. Overall, the real-robot results match the simulation trend. Targeted repair is most useful for local contact or alignment failures after the policy reaches the relevant phase.

\begin{table}[!t]
\centering
\small
\begin{tabular*}{\columnwidth}{@{}l@{\extracolsep{\fill}}rrr@{\hspace{0.8em}}}
\toprule
Task & MG & DG & \method \\
\midrule
Cup Hanging & $37.0$ & $63.0$ & $\mathbf{88.9}$ \\
Flower Insertion & $37.0$ & $66.7$ & $\mathbf{81.5}$ \\
StackCube & $44.4$ & $40.7$ & $\mathbf{85.2}$ \\
Pick Banana to Plate & $70.4$ & $88.9$ & $\mathbf{100.0}$ \\
Ring Placement & $51.9$ & $77.8$ & $\mathbf{88.9}$ \\
Drawer Pull-and-Place & $14.8$ & $37.0$ & $\mathbf{70.4}$ \\
\bottomrule
\end{tabular*}
\caption{Real-robot results. Success rates (\%) over $27$ trials per task. \method outperforms MimicGen (MG) and DemoGen (DG) on all six tasks, achieving an average success rate of $85.8\%$.}
\label{tab:real-baselines}
\end{table}

\FloatBarrier

\section{Conclusion}

\method is a failure-aware demonstration augmentation framework for improving robot manipulation policies from limited demonstrations. \method uses failed rollouts from an initially trained policy to identify states that lack sufficient corrective supervision. It localizes policy-induced failures, generates successful repair suffixes from recoverable states, and retrains the policy with greater emphasis on corrected segments. Experiments in simulation and on real robots show that this targeted repair strategy improves policy performance across a range of manipulation tasks. These results indicate that failed rollouts provide useful signals for deciding where new training data should be generated.

\method is limited by its reliance on high-fidelity simulation. Future work will reduce environment-construction costs and extend \method to more complex contact-rich failures.
 
\section*{Acknowledgments}
This work was supported in part by the National Key R\&D Program of China under Grant No. 2024YFB4707600, the NSFC under Grant No. 62125305, the Fundamental and Interdisciplinary Disciplines Breakthrough Plan of the Ministry of Education of China under Grant No. JYB2025XDXM210, the NSFC under Grant Nos. U23A20339, 62573339, and 62503380, the Natural Science Foundation of Shaanxi Province under Grant No. 2025SYSSYSZD-083, the State Grid Corporation of China Science and Technology Projects 52060025005B-439-ZN, and the Shaanxi Provincial Key R\&D Program under Grant No. 2026JC-ZDGG-17.

\bibliography{aaai2027}

\appendix
\setcounter{secnumdepth}{1}
\renewcommand{\thesection}{\Alph{section}}
\setcounter{equation}{0}
\renewcommand{\theequation}{A.\arabic{equation}}
\twocolumn[
\begin{center}
{\Large\bf Appendix}
\end{center}
\vspace{0.05in}
]
\input{fdtr_aaai_en_appendix_body}

\end{document}

%% file: fdtr_aaai_en_appendix_body.tex
\section{Complete Algorithm and Implementation Details}
\label{app:algorithm}

This appendix provides algorithmic derivations, implementation details, and additional system descriptions for reproducing \method. The goal is to make the full data-generation loop explicit: train an initial policy, expose policy failures in a task-matched simulator, localize the first failure point with a success-calibrated Score Policy, repair only recoverable suffixes, and retrain with per-step repair weights. Failed rollout actions are not used as imitation targets.

\begin{algorithm*}[!t]
\caption{Targeted Trajectory Repair}
\label{alg:ttr}
\begin{algorithmic}[1]
\Require Source demonstrations $\Dsrc$ with $N_{\mathrm{src}}=|\Dsrc|$; whole-trajectory augmentation routine $\mathcal{A}_{\mathrm{whole}}$; initial policy learner $\mathcal{L}$; final training-data size $N_{\mathrm{tot}}$; repair-data cap $K_{\mathrm{rep}}=N_{\mathrm{rep}}^{\max}$; action horizon $H_a$; candidate window $B$; maximum repair rounds $R$
\Ensure Final weighted training set $\Dtrain$ and retrained policy $\pi_{\theta^\star}$
\State Generate a whole-trajectory augmentation pool $\Daug^{\mathrm{pool}}\gets\mathcal{A}_{\mathrm{whole}}(\Dsrc)$.
\State Select $\Daug^{\mathrm{init}}\subseteq\Daug^{\mathrm{pool}}$ with $|\Daug^{\mathrm{init}}|=N_{\mathrm{tot}}-N_{\mathrm{src}}-K_{\mathrm{rep}}$.
\State Train the initial policy $\pi_{\theta_0}\gets\mathcal{L}(\Dsrc\cup\Daug^{\mathrm{init}})$.
\State Construct a task-matched simulation environment $\mathcal{E}_{\mathrm{sim}}$ from the task instruction, workspace description, selected assets, and randomized initial poses.
\State Roll out $\pi_{\theta_0}$ in $\mathcal{E}_{\mathrm{sim}}$ and store observations, actions, scores, videos, terminal predicates, and restorable simulator snapshots.
\State Partition rollouts into successful rollouts $\Dsucc^{\mathrm{roll}}$ and failed rollouts $\Dfail$ using the task success predicate.
\State Extract decision-chunk features $\varphi_{i,k}$ from successful policy rollouts.
\State Train the Score Policy $f_\psi$ on successful features only.
\State Split successful score trajectories into disjoint fit and calibration sets, $\Cfit$ and $\Ccal$.
\State Build the time-varying conformal upper band $U(k)$ from $\Cfit$ and $\Ccal$.
\State Initialize an empty repair set $\Drep\gets\emptyset$ and an empty candidate list $\mathcal{Q}$.
\ForAll{failed rollout $\tau_i\in\Dfail$}
    \State Compute scores $S_i(k)$ for each policy decision chunk.
    \State Find the first failure point $k_{f,i}=\min\{k:S_i(k)>U(k)\}$.
    \If{$k_{f,i}$ does not exist}
        \State Exclude $\tau_i$ from the repair pool.
    \Else
        \State Add $(\tau_i,k_{f,i})$ to $\mathcal{Q}$.
    \EndIf
\EndFor
\State Rank $\mathcal{Q}$ by repair value $u_i=d_i p_i\omega(q_i)$ and keep at most $K_{\mathrm{rep}}=N_{\mathrm{rep}}^{\max}$ candidates for planner calls.
\ForAll{selected candidate $(\tau_i,k_{f,i})$}
    \State Run repair-start selection to choose a simulator snapshot and generate a planner suffix.
    \If{the suffix reaches the task success predicate}
        \State Store only the successful repair suffix in $\Drep$.
    \EndIf
\EndFor
\State Let $N_{\mathrm{rep},i}=|\Drep|$, which satisfies $N_{\mathrm{rep},i}\le N_{\mathrm{rep}}^{\max}$ because unsuccessful planner attempts are discarded.
\State Select $\Daug^{\mathrm{final}}\subseteq\Daug^{\mathrm{pool}}$ with $|\Daug^{\mathrm{final}}|=N_{\mathrm{tot}}-N_{\mathrm{src}}-N_{\mathrm{rep},i}$.
\State Set $\Dtrain\gets\Dsrc\cup\Daug^{\mathrm{final}}\cup\Drep$.
\State Add per-step weights to $\Dtrain$: original and whole-trajectory augmented data keep weight $1$, while repair steps after the matched divergence receive $1+\lambda_w\gamma_w^{n-\delta}$.
\State Train $\pi_{\theta^\star}\gets\mathcal{L}(\Dtrain,\{w_{\tau,n}\})$ with the same policy architecture and training schedule used by the baselines.
\end{algorithmic}
\end{algorithm*}

\begin{algorithm*}[!t]
\caption{Repair-Start Selection and Retry}
\label{alg:repair-start}
\begin{algorithmic}[1]
\Require Failed rollout $\tau_i$; failure point $k_{f,i}$; restorable snapshots $\{z_{i,k}\}$; local window $B$; retry spacing $\Delta_{\mathrm{retry}}$; maximum extra backtrack $B_{\max}$; maximum rounds $R$; motion planner $\operatorname{Plan}$
\Ensure Successful repair suffix $\xi_i^\star$ or reject decision
\State Build candidate window $\mathcal{W}_i=\{k:\max(0,k_{f,i}-B+1)\le k\le k_{f,i}\}$.
\ForAll{$k\in\mathcal{W}_i$}
    \State Compute local divergence $r_{i,k}=d^o_{i,k}+\tfrac{1}{2}d^a_{i,k}$ and its window-normalized value $\bar{r}_{i,k}$.
    \State Assign the deterministic selector score from Eq.~(13) of the main paper, $\bar{r}_{i,k}+\lambda(k_{f,i}-k)$.
\EndFor
\State Select $k^{(0)}=\argmax_{k\in\mathcal{W}_i}\left[\bar{r}_{i,k}+\lambda(k_{f,i}-k)\right]$, with ties choosing the later snapshot.
\For{$r=0$ to $R-1$}
    \State Restore the simulator and robot state from snapshot $z_{i,k^{(r)}}$.
    \While{the restored state fails basic validity checks and $k^{(r)}>0$}
        \State Move one snapshot earlier: $k^{(r)}\gets k^{(r)}-1$ and restore again.
    \EndWhile
    \If{no valid restored state exists}
        \State \Return reject.
    \EndIf
    \State Infer the first unfinished task primitive from object relations and gripper state.
    \State Run $\operatorname{Plan}$ from the restored state through the remaining task primitives.
    \If{the planner suffix satisfies the task success predicate}
        \State \Return accepted suffix $\xi_i^\star$ with metadata $(k^{(r)},k_{f,i},r)$.
    \Else
        \State Move to an earlier candidate $k^{(r+1)}=\max(0,k^{(r)}-\Delta_{\mathrm{retry}})$, bounded by $k^{(0)}-B_{\max}$.
    \EndIf
\EndFor
\State \Return reject.
\end{algorithmic}
\end{algorithm*}

\paragraph{Implementation artifacts.}
The implementation writes a structured record for each stage. Rollout directories contain `result.json', `scores.npy', `score\_snapshots.json', and optionally `video.mp4'. Detection writes `cp\_band.npy' and `failure\_report.json' with `failure\_point'. Repair writes `ttr\_summary.json', `ttr\_episode.json', repaired-suffix videos, and composite videos. Weighted retraining writes HDF5 demonstrations with a per-step `sample\_weights' dataset and attributes recording the divergence step and source role.

\paragraph{Matched data sizes.}
All methods are compared under the same final number of training trajectories within each benchmark family. Let $N_{\mathrm{src}}=|\Dsrc|$ denote the number of source demonstrations. We distinguish the whole-trajectory augmentations used to train the initial policy, $\Daug^{\mathrm{init}}$, from the final whole-trajectory subset used for weighted retraining, $\Daug^{\mathrm{final}}$. Before failure localization and repair, the initial policy uses the source demonstrations and
\begin{equation}
N_{\mathrm{aug}}^{\mathrm{init}}
=
N_{\mathrm{tot}}-N_{\mathrm{src}}-N_{\mathrm{rep}}^{\max}
\end{equation}
whole-trajectory augmentations. This prevents the initial policy from using extra augmentation that is later replaced by repair data.

We set the number of repair candidates considered for repair-data generation to $K_{\mathrm{rep}}=N_{\mathrm{rep}}^{\max}$. The repair-value ranking selects at most $K_{\mathrm{rep}}$ candidates for planner calls, and each selected candidate may invoke up to $R$ planner attempts during retry. Since unsuccessful planner attempts are discarded, the final number of accepted repairs is
\begin{equation}
N_{\mathrm{rep},i}=|\Drep|\le N_{\mathrm{rep}}^{\max}.
\end{equation}
The final whole-trajectory subset then has size
\begin{equation}
N_{\mathrm{aug},i}
=
N_{\mathrm{tot}}-N_{\mathrm{src}}-N_{\mathrm{rep},i}.
\end{equation}
The final training set therefore contains $N_{\mathrm{src}}$ source demonstrations, $N_{\mathrm{aug},i}$ whole-trajectory augmentations, and $N_{\mathrm{rep},i}$ successful repair suffixes. If fewer repairs are accepted than the repair-data cap, additional whole-trajectory augmentations fill the missing count, so the final training-data size remains fixed and only the internal composition of \method changes.

In the reported experiments, $N_{\mathrm{src}}=10$. For simulation, robosuite under the D1-scale setting uses $N_{\mathrm{tot}}=1000$ and $N_{\mathrm{rep}}^{\max}=300$, giving the data composition $10+690+300=1000$ when the repair-data cap is reached. ManiSkill3 uses the corresponding smaller training-data size $N_{\mathrm{tot}}=100$ and $N_{\mathrm{rep}}^{\max}=30$, giving $10+60+30=100$ when the repair-data cap is reached. For real-robot experiments, we use $N_{\mathrm{tot}}=310$ and $N_{\mathrm{rep}}^{\max}=100$, giving $10+200+100=310$ when the repair-data cap is reached.

\paragraph{Generation accounting.}
Candidate acceptance counts each selected failure once and records whether any retry yields a retained suffix. Attempts per retained suffix count all repair-backend calls (Section~\ref{app:selector-repair}), including failed retries, and divide by the number of retained suffixes.

\subsection{Derivation Details Omitted from the Main Paper}
\label{app:core-equations}

The main paper presents \method as an algorithmic pipeline. Here we spell out the derivation behind the formulas used in the implementation. The invariant object is the expected imitation risk after adding a finite repair set:
\begin{equation}
\mathcal{R}(\theta;\Dtrain)
=
\sum_{\traj\in\Dtrain}\sum_n
w_{\traj,n}\,
\ell\!\left(\pi_\theta(o_{\traj,n}),a_{\traj,n}\right).
\end{equation}
All detection, selection, and weighting rules below are proxies for reducing this risk by placing additional successful supervision near learner-induced failure states.

\paragraph{Object-frame trajectory transfer.}
Let $T_t^{\mathrm{EE}}\in SE(3)$ be the end-effector command pose at time $t$ and let $T_t^{O_\ell}$ be the pose of object $O_\ell$. During an object-interaction segment, the relevant invariant is the local end-effector pose in the object frame:
\begin{equation}
G_t^\ell
=
\left(T_t^{O_\ell}\right)^{-1}T_t^{\mathrm{EE}} .
\end{equation}
For pose-conditioned augmentation, the source and target interaction should share the same local relation, $\hat{G}_t^\ell=G_t^\ell$. If the target object pose is $\hat{T}_t^{O_\ell}$, then
\begin{equation}
\left(\hat{T}_t^{O_\ell}\right)^{-1}\hat{T}_t^{\mathrm{EE}}
=
\left(T_t^{O_\ell}\right)^{-1}T_t^{\mathrm{EE}},
\end{equation}
which gives the transformed command
\begin{equation}
\hat{T}_t^{\mathrm{EE}}
=
\hat{T}_t^{O_\ell}
\left(T_t^{O_\ell}\right)^{-1}
T_t^{\mathrm{EE}} .
\label{eq:app-ee-transfer}
\end{equation}
When the object is treated as rigidly displaced from its initial pose by
\begin{equation}
\Delta T^{O_\ell}
=
\hat{T}_0^{O_\ell}\left(T_0^{O_\ell}\right)^{-1},
\end{equation}
the transfer reduces to the left-action form
\begin{equation}
\hat{T}_t^{\mathrm{EE}}
=
\Delta T^{O_\ell}T_t^{\mathrm{EE}} .
\end{equation}
Equivalently, under a row-vector convention this appears as right multiplication by the inverse convention's transform. This is the convention behind the compact command notation in the main paper.

For a source demonstration segmented into object-interaction segments $\tau_\ell^{\mathrm{s}}$ and free-space segments $\tau_\ell^{\mathrm{m}}$, the generated action sequence is therefore
\begin{equation}
\begin{aligned}
\hat{A}^{\mathrm{EE}}[\tau_\ell^{\mathrm{s}}]
&=
\{\Delta T^{O_\ell}T_t^{\mathrm{EE}}:t\in\tau_\ell^{\mathrm{s}}\},\\
\hat{A}^{\mathrm{EE}}[\tau_\ell^{\mathrm{m}}]
&=
\operatorname{Plan}\!\left(
\hat{T}_{b(\ell-1)}^{\mathrm{EE}},
\hat{T}_{a(\ell)}^{\mathrm{EE}}
\right),
\end{aligned}
\end{equation}
where $b(\ell-1)$ is the end of the previous transformed skill segment and $a(\ell)$ is the start of the next transformed skill segment. Thus whole-trajectory augmentation preserves object-relative contacts and uses planning only for connectors whose geometry changes after retargeting.

\paragraph{Why latent energy is the Score Policy statistic.}
The flow-matching path for a successful feature $\varphi$ and Gaussian noise $\epsilon\sim\mathcal{N}(0,I)$ is
\begin{equation}
X_s=(1-s)\varphi+s\epsilon,\qquad \dot{X}_s=\epsilon-\varphi .
\end{equation}
The square-loss flow objective has the conditional-mean minimizer
\begin{equation}
f_{\psi^\star}(x,s)
=
\E[\epsilon-\varphi\mid X_s=x],
\end{equation}
because for any candidate $f$,
\begin{equation}
\E\!\left[\|f(X_s,s)-\dot{X}_s\|_2^2\mid X_s=x\right]
\end{equation}
is minimized by the conditional expectation of $\dot{X}_s$. At detection time we use the one-step map from the observed feature at $s=0$:
\begin{equation}
Z_{i,k}
=
\varphi_{i,k}+f_{\psi^\star}(\varphi_{i,k},0).
\end{equation}
Evaluating the mapped feature under the standard Gaussian reference gives
\begin{equation}
-\log p_0(Z_{i,k})
=
\frac{d}{2}\log(2\pi)+\frac{1}{2}\|Z_{i,k}\|_2^2 .
\end{equation}
Dropping the constant gives the implemented score
\begin{equation}
S_i(k)=\frac{1}{2}\|Z_{i,k}\|_2^2 .
\end{equation}
Because this one-step endpoint update serves as an empirical score statistic rather than an exact normalizing-flow likelihood, $S_i(k)$ is evaluated as an energy under the standard Gaussian reference and its detection threshold is calibrated from held-out successful rollouts.

\paragraph{Functional conformal band.}
For successful score trajectories, the fit split estimates
\begin{equation}
\mu(k)=\frac{1}{|\Cfit|}\sum_{j\in\Cfit}S_j(k),
\end{equation}
and a positive modulation $m(k)$. In practice, $m(k)$ is estimated from a central subset $\Cfit^\beta$ to reduce the effect of rare successful outliers:
\begin{equation}
\begin{aligned}
D_j&=\max_k |S_j(k)-\mu(k)|,\\
\Cfit^\beta
&=\left\{j\in\Cfit:D_j\le
\operatorname{Quantile}_{1-\beta}(\{D_\ell\}_{\ell\in\Cfit})\right\},\\
m(k)&=\max_{j\in\Cfit^\beta}|S_j(k)-\mu(k)|+\epsilon_m .
\end{aligned}
\end{equation}
For each calibration trajectory,
\begin{equation}
R_j=\max_k\frac{|S_j(k)-\mu(k)|}{m(k)} .
\end{equation}
Let $r_\alpha=\lceil(|\Ccal|+1)(1-\alpha)\rceil$ and let $q_\alpha$ be the $r_\alpha$-th order statistic of $\{R_j:j\in\Ccal\}$, clipped to the largest available value when needed. Under exchangeability of successful score trajectories,
\begin{equation}
\Prob\!\left(R_{\mathrm{new}}\le q_\alpha\right)\ge 1-\alpha .
\end{equation}
The event $R_{\mathrm{new}}\le q_\alpha$ implies
\begin{equation}
\mu(k)-q_\alpha m(k)
\le S_{\mathrm{new}}(k)\le
\mu(k)+q_\alpha m(k)
\quad\forall k.
\end{equation}
Since \method only treats high energy as abnormal, it uses the one-sided upper band
\begin{equation}
U(k)=\mu(k)+q_\alpha m(k),
\end{equation}
which yields the trajectory-level false-positive control
\begin{equation}
\Prob\!\left(\exists k:S_{\mathrm{new}}(k)>U(k)\right)\le \alpha
\end{equation}
for successful rollouts up to the usual finite-sample conformal discreteness.

\paragraph{From failure localization to repair utility.}
Let $\mathcal{F}=\{x_i\}_{i=1}^{M}$ denote localized failure states. If one accepted repair near $x$ produces policy improvement proportional to the probability mass of similar failures and to the chance that the state is recoverable, then the ideal value has the form
\begin{equation}
U_{\mathrm{repair}}(x,q)
\propto
p_{\mathrm{fail}}(x)\,
p_{\mathrm{rec}}(x,q)\,
c_{\mathrm{stage}}(q).
\end{equation}
\method uses plug-in estimates for these three factors. A Gaussian kernel density estimates recurrent failure mass,
\begin{equation}
\hat{p}_{\mathrm{fail}}(x_i)
=
\frac{1}{M}\sum_{j=1}^{M}
\exp\!\left[-\frac{\|x_i-x_j\|_2^2}{2h_d^2}\right],
\end{equation}
same-stage proximity to successful behavior approximates recoverability,
\begin{equation}
\hat{p}_{\mathrm{rec}}(x_i,q_i)
=
\left(
\min_{z\in\mathcal{S}_{q_i}}\|x_i-z\|_2+\epsilon_p
\right)^{-1},
\end{equation}
and a stage prior emphasizes contact-sensitive phases,
\begin{equation}
c_{\mathrm{stage}}(q_i)
=
1+\lambda_q\ind[q_i\in\mathcal{Q}_{\mathrm{cs}}].
\end{equation}
Substitution gives the repair ranking score
\begin{equation}
u_i
=
d_i p_i\omega(q_i),
\end{equation}
where $d_i=\hat{p}_{\mathrm{fail}}(x_i)$, $p_i=\hat{p}_{\mathrm{rec}}(x_i,q_i)$, and $\omega(q_i)=c_{\mathrm{stage}}(q_i)$.

\paragraph{From recoverability to the local repair-start selector.}
The repair-start index should be early enough for the planner to recover but late enough to avoid replaying solved prefix behavior. The local candidate window terminates at the failure point,
\begin{equation}
\mathcal{W}_i
=
\{k:\max(0,k_{f,i}-B+1)\le k\le k_{f,i}\}.
\end{equation}
For a candidate $k\in\mathcal{W}_i$, define local divergence from successful behavior by
\begin{equation}
r_{i,k}=d^o_{i,k}+\tfrac{1}{2}d^a_{i,k},
\end{equation}
where $d^o_{i,k}$ and $d^a_{i,k}$ are nearest-neighbor observation and action-context distances to same-stage successful data. After max-normalization inside $\mathcal{W}_i$,
\begin{equation}
\bar{r}_{i,k}
=
\frac{r_{i,k}}
{\max_{j\in\mathcal{W}_i}r_{i,j}+\epsilon_r}.
\end{equation}
\method uses the deterministic local selector from the main paper,
\begin{equation}
k_{r,i}
=
\argmax_{k\in\mathcal{W}_i}
\left[
\bar{r}_{i,k}+\lambda(k_{f,i}-k)
\right],
\end{equation}
with the later snapshot selected under exact ties. This is a deterministic rule and does not introduce an additional learned model.

\paragraph{Why failed prefixes are excluded and repaired steps are weighted.}
Let a failed rollout prefix contain learner actions $a^{\pi}_{i,n}$ and let the planner suffix contain successful repair actions $a^\star_{i,n}$. Full splicing would optimize
\begin{equation}
\sum_{n<n_{r,i}}\ell(\pi_\theta(o_{i,n}),a^\pi_{i,n})
+
\sum_{n\ge n_{r,i}}\ell(\pi_\theta(o_{i,n}),a^\star_{i,n}),
\end{equation}
whose first term imitates the behavior that led toward failure. \method therefore keeps only the second term as repair supervision. To focus learning near the localized correction, it uses
\begin{equation}
w_{\traj,n}=
\begin{cases}
1+\lambda_w\gamma_w^{\,n-\delta(\traj)},&
\traj\in\Drep,\ n\ge\delta(\traj),\\
1,&\text{otherwise},
\end{cases}
\end{equation}
and minimizes
\begin{equation}
\theta^\star
=
\argmin_\theta
\sum_{\traj\in\Dsrc\cup\Daug\cup\Drep}\sum_n
w_{\traj,n}\,
\ell\!\left(\pi_\theta(o_{\traj,n}),a_{\traj,n}\right).
\end{equation}
The resulting gradient contribution of a repair suffix is
\begin{equation}
\nabla_\theta\mathcal{R}_{\mathrm{rep}}
=
\sum_{\traj\in\Drep}\sum_{n\ge\delta(\traj)}
\left(1+\lambda_w\gamma_w^{n-\delta(\traj)}\right)
\nabla_\theta\ell_{\theta}(\traj,n),
\end{equation}
so the correction receives the largest boost at the matched divergence step and smoothly returns to the base imitation weight as the suffix proceeds toward already-covered terminal behavior.

\section{VLM-Based Task-Matched Real-to-Sim Environment Construction}
\label{app:sim-construction}
\label{app:environment-construction}

This section provides the implementation details of the task-matched
simulation environments used for policy rollout, failure localization,
and planner-based repair. The objective of environment construction is
to preserve the task-relevant geometry and interaction structure of the
corresponding real workspace, while allowing valid variations in object
initialization. The generated environments are not used as standalone
task-generation benchmarks. They provide physics simulation in which
the initially trained policy can expose execution failures under contact
dynamics.

\subsection{Environment Definition}

For task $i$, the environment-construction module receives a
natural-language task instruction $\ell_i^{\mathrm{task}}$ and a
workspace description $\ell_i^{\mathrm{ws}}$:
\begin{equation}
    \mathcal{X}_i =
    \left(
        \ell_i^{\mathrm{task}},
        \ell_i^{\mathrm{ws}}
    \right).
\end{equation}
The task instruction specifies the manipulation objective, such as
hanging a cup on a rack or inserting a flower into a container. The
workspace description specifies the robot, support surfaces,
task-relevant objects, static fixtures, approximate object locations,
and camera arrangement.

The output is an executable Isaac Sim environment
\begin{equation}
    \mathcal{M}_i =
    \left(
        \mathcal{R}_i,
        \mathcal{W}_i,
        \mathcal{O}_i,
        \mathcal{C}_i,
        \Theta_i,
        g_i^{\mathrm{task}}
    \right),
\end{equation}
where $\mathcal{R}_i$ denotes the robot and gripper model,
$\mathcal{W}_i$ denotes the workspace geometry, $\mathcal{O}_i$ is the
set of task-relevant objects, $\mathcal{C}_i$ specifies the camera
configuration, $\Theta_i$ contains the physical parameters, and
$g_i^{\mathrm{task}}$ is the task-success predicate. All object poses,
camera poses, and robot states are represented in the robot-base
coordinate frame.

\subsection{Structured Task and Scene Parsing}

A vision-language model converts the textual inputs into a structured
scene graph and an ordered task-stage sequence:
\begin{equation}
    \left(
        \mathcal{G}_i,
        \mathcal{P}_i
    \right)
    =
    F_{\mathrm{VLM}}
    \left(
        \ell_i^{\mathrm{task}},
        \ell_i^{\mathrm{ws}}
    \right).
    \label{eq:vlm-scene-parse}
\end{equation}
The VLM provider and model are logged with the exported task YAML. The
YAML stores object entries, object roles, initial-pose ranges, target
relations, task primitives, success predicates, camera settings, and
randomization switches. The final YAML is manually inspected for scene
correctness, object identity, and success-predicate sanity before data
collection. This inspection does not introduce per-rollout failure
labels.

The scene graph is defined as
\begin{equation}
    \mathcal{G}_i =
    \left(
        \mathcal{V}_i,
        \mathcal{E}_i
    \right),
\end{equation}
where each node $v_j \in \mathcal{V}_i$ represents one physical entity:
\begin{equation}
    v_j =
    \left(
        c_j,
        r_j,
        \eta_j,
        \alpha_j,
        \widehat{\mathbf{d}}_j,
        \Pi_j
    \right).
    \label{eq:scene-node}
\end{equation}
Here, $c_j$ is the semantic category of the object, $r_j$ is its task
role, $\eta_j$ denotes whether the object is rigid, articulated, or
static, $\alpha_j$ contains explicitly specified semantic attributes,
$\widehat{\mathbf{d}}_j \in \mathbb{R}^{3}$ is the estimated or
measured object size, and $\Pi_j$ defines the admissible initial-pose
region.

The task role belongs to
\begin{equation}
\begin{aligned}
    r_j \in \{&
        \texttt{manipulated},
        \texttt{target},\\
        &\texttt{support},
        \texttt{container},\\
        &\texttt{fixture},
        \texttt{obstacle}
    \}.
\end{aligned}
\end{equation}
Each directed edge is represented as
\begin{equation}
    e_{jk} =
    \left(
        v_j,
        \rho_{jk},
        v_k
    \right)
    \in \mathcal{E}_i,
\end{equation}
where $\rho_{jk}$ describes the spatial or interaction relation between
two objects. We normalize natural-language expressions into a finite
relation set:
\begin{equation}
\begin{split}
    \rho_{jk} \in
    \{
        &\texttt{inside},
        \texttt{on\_top},
        \texttt{left\_of},
        \texttt{right\_of},\\
        &\texttt{front\_of},
        \texttt{behind},
        \texttt{near},
        \texttt{attached\_to}
    \}.
\end{split}
\end{equation}
Attributes that are not explicitly specified by the input are not added
to the scene graph. In particular, the VLM is not allowed to invent
object colors, dimensions, materials, or asset identifiers. The VLM
predicts symbolic object descriptions and relations, while concrete USD
assets and numerical object poses are resolved by deterministic
modules.

The task instruction is additionally decomposed into an ordered sequence
\begin{equation}
    \mathcal{P}_i =
    \left(
        p_{i,1},
        p_{i,2},
        \ldots,
        p_{i,M_i}
    \right),
\end{equation}
where each task stage is
\begin{equation}
    p_{i,m} =
    \left(
        a_{i,m},
        o_{i,m}^{\mathrm{src}},
        o_{i,m}^{\mathrm{tgt}},
        \kappa_{i,m}
    \right).
    \label{eq:task-stage}
\end{equation}
Here, $a_{i,m}$ is the manipulation primitive,
$o_{i,m}^{\mathrm{src}}$ is the manipulated object,
$o_{i,m}^{\mathrm{tgt}}$ is the target object or region, and
$\kappa_{i,m}$ describes the stage-completion condition. The primitive
set used in our environments is
\begin{equation}
\begin{aligned}
    a_{i,m} \in \{&
        \texttt{reach},
        \texttt{grasp},
        \texttt{lift},\\
        &\texttt{place},
        \texttt{push},
        \texttt{pull},\\
        &\texttt{insert},
        \texttt{hang},
        \texttt{release}
    \}.
\end{aligned}
\end{equation}
The stage decomposition is used to determine which objects and target
regions must be instantiated and checked for reachability. It does not
provide failure labels to the Score Policy.

\subsection{Task-Role-Aware USD Asset Retrieval}

We maintain an indexed USD asset library
\begin{equation}
    \mathcal{A}
    =
    \left\{
        A_1,
        A_2,
        \ldots,
        A_L
    \right\}.
\end{equation}
Each asset $A_l$ is associated with metadata
\begin{equation}
    z_l =
    \left(
        c_l,
        \eta_l,
        \alpha_l,
        \mathbf{d}_l,
        q_l,
        \Gamma_l^{\mathrm{vis}},
        \Gamma_l^{\mathrm{col}}
    \right),
\end{equation}
where $c_l$ is the semantic category, $\eta_l$ is the body type,
$\alpha_l$ contains semantic attributes, $\mathbf{d}_l$ is the
axis-aligned asset size, $q_l$ describes articulation metadata, and
$\Gamma_l^{\mathrm{vis}}$ and $\Gamma_l^{\mathrm{col}}$ are the visual
and collision geometries.

For scene node $v_j$, we first construct a candidate set using hard
semantic and structural constraints:
\begin{equation}
\begin{split}
    \mathcal{A}_j^{\mathrm{cand}}
    =
    \{
        A_l \in \mathcal{A}
        \mid\;&
        c_l \simeq c_j,\\
        &\eta_l = \eta_j,\\
        &q_l \simeq \widehat{q}_j
    \}.
\end{split}
\label{eq:asset-candidates}
\end{equation}
The symbol $\simeq$ denotes semantic or structural compatibility, and
$\widehat{q}_j$ is the optional articulation request inferred for node
$v_j$. The articulation constraint is omitted for rigid objects.
Candidate assets are ranked using
\begin{equation}
\begin{split}
    S_{\mathrm{asset}}
    \left(
        A_l,
        v_j
    \right)
    =
    &\lambda_{\mathrm{sem}}
    S_{\mathrm{sem}}
    \left(
        A_l,
        v_j
    \right)\\
    &+
    \lambda_{\mathrm{attr}}
    S_{\mathrm{attr}}
    \left(
        A_l,
        v_j
    \right)\\
    &+
    \lambda_{\mathrm{size}}
    S_{\mathrm{size}}
    \left(
        A_l,
        v_j
    \right)\\
    &+
    \lambda_{\mathrm{role}}
    S_{\mathrm{role}}
    \left(
        A_l,
        r_j
    \right).
\end{split}
\label{eq:asset-score}
\end{equation}
The semantic score compares the requested object category with the
indexed asset category. The attribute score measures agreement between
explicitly specified properties. The size score is defined as
\begin{equation}
    S_{\mathrm{size}}
    \left(
        A_l,
        v_j
    \right)
    =
    \exp
    \left(
        -
        \left\|
            \log
            \frac{\mathbf{d}_l}
                 {\widehat{\mathbf{d}}_j}
        \right\|_1
    \right),
    \label{eq:size-score}
\end{equation}
where the ratio and logarithm are applied element-wise. When real
dimensions are unavailable, category-level nominal dimensions are used
only for asset ranking.

The task-role score favors assets that preserve the local geometry
required by the task. For example, hanging tasks require a cup with an
unobstructed handle and a rack with a compatible hook, while insertion
tasks require geometrically compatible inserted and receiving objects.
The selected asset is
\begin{equation}
    A_j^\star
    =
    \argmax_{A_l \in \mathcal{A}_j^{\mathrm{cand}}}
    S_{\mathrm{asset}}
    \left(
        A_l,
        v_j
    \right).
    \label{eq:asset-selection}
\end{equation}
When measured real-object dimensions are available, we apply an
isotropic scaling factor
\begin{equation}
    s_j
    =
    \operatorname{median}_{d \in \{x,y,z\}}
    \frac{
        \widehat{d}_{j,d}
    }{
        d_{A_j^\star,d}
    }.
    \label{eq:asset-scaling}
\end{equation}
The factor is clipped to a predefined interval
$[s_{\min},s_{\max}]$ to avoid excessive mesh deformation. Isotropic
scaling preserves the local shape of interaction parts more reliably
than independent scaling along each axis.

\subsection{Relation-Constrained Pose Sampling}

Let
\begin{equation}
    T_j =
    \left(
        R_j,
        \mathbf{p}_j
    \right)
    \in SE(3)
\end{equation}
denote the initial 6-DoF pose of object $j$. A candidate pose is sampled
from the admissible region encoded by the scene node:
\begin{equation}
    T_j
    \sim
    q_j
    \left(
        T
        \mid
        \Pi_j,
        \mathcal{E}_i,
        \mathcal{W}_i
    \right).
    \label{eq:pose-sampling}
\end{equation}
The support of $q_j$ is constrained by the workspace bounds, support
surfaces, approximate real-object initialization range, and the
relations involving object $j$. For tabletop objects, the vertical
coordinate is determined by the support surface, while horizontal
position and yaw are sampled within the task-specific range.

For each relation type $\rho$, we define a constraint residual
\begin{equation}
    \phi_{\rho}
    \left(
        T_j,
        T_k
    \right).
\end{equation}
A relation is satisfied when
\begin{equation}
    \phi_{\rho}
    \left(
        T_j,
        T_k
    \right)
    \leq 0.
\end{equation}
The overall relational-validity indicator is
\begin{equation}
    I_{\mathrm{rel}}
    =
    \prod_{
        (v_j,\rho_{jk},v_k)
        \in \mathcal{E}_i
    }
    \mathbb{I}
    \left[
        \phi_{\rho_{jk}}
        \left(
            T_j,
            T_k
        \right)
        \leq 0
    \right].
    \label{eq:relation-validity}
\end{equation}
For example, the \texttt{near} relation is implemented as
\begin{equation}
\begin{split}
    \phi_{\mathrm{near}}
    \left(
        T_j,
        T_k
    \right)
    =
    \max
    \big(
        &d_{\min}
        -
        \|
            \mathbf{p}_j
            -
            \mathbf{p}_k
        \|_2,\\
        &
        \|
            \mathbf{p}_j
            -
            \mathbf{p}_k
        \|_2
        -
        d_{\max}
    \big).
\end{split}
\end{equation}
The \texttt{left\_of} relation is satisfied when
\begin{equation}
    p_{j,x}
    +
    \epsilon_{\mathrm{rel}}
    \leq
    p_{k,x},
\end{equation}
where the $x$-axis is defined in the robot-base coordinate frame.

For an object $j$ placed on a support object $k$, we require
\begin{equation}
    \left|
        z_j^{\mathrm{bottom}}
        -
        z_k^{\mathrm{top}}
    \right|
    \leq
    \epsilon_z
\end{equation}
and
\begin{equation}
    r_{\mathrm{sup}}
    \left(
        j,
        k
    \right)
    =
    \frac{
        \operatorname{Area}
        \left(
            B_j^{xy}
            \cap
            B_k^{xy}
        \right)
    }{
        \operatorname{Area}
        \left(
            B_j^{xy}
        \right)
    }
    \geq
    \tau_{\mathrm{sup}},
    \label{eq:support-overlap}
\end{equation}
where $B_j^{xy}$ denotes the horizontal projection of the object support
footprint.

For an object $j$ placed inside container $k$, its collision geometry
must lie inside the valid container volume $\Omega_k^{\mathrm{in}}$ up
to a tolerance:
\begin{equation}
    \Gamma_j^{\mathrm{col}}
    \left(
        T_j
    \right)
    \subseteq
    \Omega_k^{\mathrm{in}}
    \oplus
    \mathcal{B}
    \left(
        \epsilon_{\mathrm{in}}
    \right),
    \label{eq:inside-constraint}
\end{equation}
where $\oplus$ is the Minkowski sum and $\mathcal{B}(\epsilon_{\mathrm{in}})$
is a tolerance ball.

\subsection{Geometric and Physical Validity Checks}

A sampled scene configuration is represented by
\begin{equation}
    \mathbf{T}_i =
    \left\{
        T_j
    \right\}_{j=1}^{|\mathcal{V}_i|}.
\end{equation}
We retain a configuration only when it passes all geometric, physical,
kinematic, and visual checks:
\begin{equation}
\begin{split}
    I_{\mathrm{valid}}
    \left(
        \mathbf{T}_i
    \right)
    =
    &I_{\mathrm{rel}}
    I_{\mathrm{col}}
    I_{\mathrm{sup}}
    I_{\mathrm{settle}}\\
    &\cdot
    I_{\mathrm{reach}}
    I_{\mathrm{view}}
    I_{\mathrm{task}}.
\end{split}
\label{eq:scene-validity}
\end{equation}
A configuration is accepted only when $I_{\mathrm{valid}}(\mathbf{T}_i)=1$.

\paragraph{Collision validity.}
Let $\Gamma_j^{\mathrm{col}}(T_j)$ denote the transformed collision
geometry of object $j$, and let $d_{\mathrm{sd}}(\cdot,\cdot)$ be the
signed separation distance, which is negative under penetration. We
define
\begin{equation}
\begin{split}
    I_{\mathrm{col}}
    =
    &\prod_{j<k}
    \mathbb{I}
    \left[
        d_{\mathrm{sd}}
        \left(
            \Gamma_j^{\mathrm{col}}(T_j),
            \Gamma_k^{\mathrm{col}}(T_k)
        \right)
        \geq
        -
        \epsilon_{\mathrm{col}}
    \right]\\
    &\cdot
    \prod_j
    \mathbb{I}
    \left[
        d_{\mathrm{sd}}
        \left(
            \Gamma_j^{\mathrm{col}}(T_j),
            \Gamma_{\mathrm{robot}}^{\mathrm{col}}
        \right)
        \geq
        -
        \epsilon_{\mathrm{col}}
    \right].
\end{split}
\label{eq:collision-validity}
\end{equation}
This check removes object-object penetration, object-robot collision,
and invalid intersection with static workspace geometry.

\paragraph{Support validity.}
Objects assigned to a support surface must satisfy the support-overlap
condition above. We additionally require the projected
center of mass to lie within the support polygon:
\begin{equation}
    \operatorname{proj}_{xy}
    \left(
        \mathbf{c}_j^{\mathrm{com}}
    \right)
    \in
    \mathcal{H}_k^{\mathrm{sup}},
    \label{eq:com-support}
\end{equation}
where $\mathcal{H}_k^{\mathrm{sup}}$ is the valid support region of
object $k$. The corresponding indicator is denoted by
$I_{\mathrm{sup}}$.

\paragraph{Physics-settling validity.}
After scene instantiation, we simulate the environment for
$H_{\mathrm{settle}}$ steps without robot actions. For each non-fixed
object, we measure the translational displacement, orientation change,
linear velocity, and angular velocity:
\begin{equation}
    \Delta p_j
    =
    \left\|
        \mathbf{p}_j^{H_{\mathrm{settle}}}
        -
        \mathbf{p}_j^{0}
    \right\|_2,
\end{equation}
\begin{equation}
    \Delta R_j
    =
    \cos^{-1}
    \left(
        \frac{
            \operatorname{tr}
            \left(
                (R_j^0)^\top
                R_j^{H_{\mathrm{settle}}}
            \right)
            -
            1
        }{
            2
        }
    \right).
\end{equation}
The settling check is
\begin{equation}
\begin{split}
    I_{\mathrm{settle}}
    =
    \prod_j
    &
    \mathbb{I}
    \left[
        \Delta p_j
        \leq
        \epsilon_p
    \right]
    \mathbb{I}
    \left[
        \Delta R_j
        \leq
        \epsilon_R
    \right]\\
    &\cdot
    \mathbb{I}
    \left[
        \|
            \mathbf{v}_j^{H_{\mathrm{settle}}}
        \|_2
        \leq
        \epsilon_v
    \right]
    \mathbb{I}
    \left[
        \|
            \boldsymbol{\omega}_j^{H_{\mathrm{settle}}}
        \|_2
        \leq
        \epsilon_\omega
    \right].
\end{split}
\label{eq:settling-validity}
\end{equation}
This step rejects floating objects, unstable support configurations,
unintended tipping, and objects that slide outside their admissible
initialization regions.

\subsection{Robot Reachability and Planning Feasibility}

For every manipulation stage $p_{i,m}$, the environment generator
constructs a set of task-relevant candidate end-effector poses
\begin{equation}
    \mathcal{X}_{i,m}^{E}
    =
    \left\{
        X_{i,m,1}^{E},
        \ldots,
        X_{i,m,N_m}^{E}
    \right\}.
\end{equation}
These poses are defined relative to the manipulated object or target
object and include pre-contact, contact, and post-contact candidates
when applicable. Let $\mathrm{FK}(\mathbf{q})$ denote the robot forward
kinematics, and let $\mathcal{Q}_{\mathrm{free}}$ denote the
collision-free configuration space.

A candidate pose is kinematically feasible if
\begin{equation}
    \exists\,
    \mathbf{q}_{i,m,n}
    \in
    \mathcal{Q}_{\mathrm{free}}
    \quad
    \text{s.t.}
    \quad
    \mathrm{FK}
    \left(
        \mathbf{q}_{i,m,n}
    \right)
    =
    X_{i,m,n}^{E}.
    \label{eq:ik-feasibility}
\end{equation}
We further require a collision-free path from the initial robot
configuration $\mathbf{q}_0$:
\begin{equation}
\begin{split}
    \exists\,
    \xi_{i,m,n}:
    [0,1]
    \rightarrow
    \mathcal{Q}_{\mathrm{free}}
    \quad
    \text{s.t.}\quad
    &
    \xi_{i,m,n}(0)
    =
    \mathbf{q}_0,\\
    &
    \xi_{i,m,n}(1)
    =
    \mathbf{q}_{i,m,n}.
\end{split}
\label{eq:path-feasibility}
\end{equation}
A task stage is considered reachable when at least one candidate pose
satisfies both the kinematic-feasibility and path-feasibility
conditions. The complete reachability indicator is
\begin{equation}
\begin{aligned}
    I_{\mathrm{reach}}
    &=
    \prod_{m \in \mathcal{P}_i^{\mathrm{critical}}}
    \mathbb{I}
    \left[
        \exists n:
        \chi^{\mathrm{ik}}_{i,m,n}
        \chi^{\mathrm{path}}_{i,m,n}
        =
        1
    \right],
\end{aligned}
    \label{eq:reachability-indicator}
\end{equation}
where $\chi^{\mathrm{ik}}_{i,m,n}$ and
$\chi^{\mathrm{path}}_{i,m,n}$ denote the two feasibility checks above,
and $\mathcal{P}_i^{\mathrm{critical}}$ contains the task stages
requiring contact with a manipulated or target object. This validation
prevents policy rollouts from being collected in scenes where the task is
impossible because the relevant object or target region lies outside the
robot workspace.

\subsection{Camera Configuration and Visibility Check}

The simulation uses the same camera arrangement as the corresponding
policy interface. For camera $c$, let $K_c$ denote the intrinsic matrix
and let $T_B^{C_c}$ denote its pose relative to the robot base. A 3D
point $\widetilde{\mathbf{x}}_B$ in homogeneous robot-base coordinates
is projected into the image as
\begin{equation}
    \widetilde{\mathbf{u}}_c
    \propto
    K_c
    \begin{bmatrix}
        I_{3\times3} & \mathbf{0}
    \end{bmatrix}
    T_{C_c}^{B}
    \widetilde{\mathbf{x}}_B.
    \label{eq:camera-projection}
\end{equation}
For a fixed third-person camera, $T_B^{C_c}$ remains constant. For a
wrist-mounted camera,
\begin{equation}
    T_B^{C_{\mathrm{wrist}}}
    \left(
        \mathbf{q}_t
    \right)
    =
    T_B^{E}
    \left(
        \mathbf{q}_t
    \right)
    T_E^{C_{\mathrm{wrist}}},
    \label{eq:wrist-camera}
\end{equation}
where $T_B^{E}(\mathbf{q}_t)$ is obtained from robot forward kinematics
and $T_E^{C_{\mathrm{wrist}}}$ is the calibrated
camera-to-end-effector transform.

We render object-instance masks to evaluate visibility. Let $M_{j,c}$
denote the visible mask of object $j$ from camera $c$, and let
$\overline{M}_{j,c}$ denote the mask obtained when the object is
rendered without occluding objects. The visibility ratio is
\begin{equation}
    r_{\mathrm{vis}}
    \left(
        j,
        c
    \right)
    =
    \frac{
        |M_{j,c}|
    }{
        |\overline{M}_{j,c}|
        +
        \epsilon
    }.
    \label{eq:visibility-ratio}
\end{equation}
The scene passes the visibility check when each task-relevant object is
sufficiently visible in at least one policy camera:
\begin{equation}
    I_{\mathrm{view}}
    =
    \prod_{j \in \mathcal{O}_i^{\mathrm{task}}}
    \mathbb{I}
    \left[
        \max_{c \in \mathcal{C}_i}
        r_{\mathrm{vis}}
        \left(
            j,
            c
        \right)
        \geq
        \tau_{\mathrm{vis}}
    \right].
    \label{eq:visibility-check}
\end{equation}
This check rejects configurations in which manipulated objects or
target regions are outside the camera field of view or are severely
occluded at initialization.

\subsection{Task-Geometric Feasibility}

Collision-free placement and robot reachability do not guarantee that
the task itself is geometrically achievable. We therefore check the
compatibility of task-relevant object parts. Let
$\mathcal{S}_i^{\mathrm{goal}}$ be the set of states satisfying the
task-success predicate:
\begin{equation}
    \mathcal{S}_i^{\mathrm{goal}}
    =
    \left\{
        s
        \mid
        g_i^{\mathrm{task}}(s)
        =
        1
    \right\}.
\end{equation}
Let $\mathcal{S}_i^{\mathrm{free}}$ denote states without invalid object
penetration or robot collision. A necessary task-feasibility condition
is
\begin{equation}
    \mathcal{S}_i^{\mathrm{goal}}
    \cap
    \mathcal{S}_i^{\mathrm{free}}
    \neq
    \varnothing.
    \label{eq:nonempty-goal}
\end{equation}
In practice, this nonempty-goal condition is checked using
task-specific geometric conditions. For insertion, the receiving
opening must provide sufficient clearance:
\begin{equation}
    d_{\mathrm{opening}}
    -
    d_{\mathrm{inserted}}
    \geq
    \epsilon_{\mathrm{clear}}.
\end{equation}
For ring placement,
\begin{equation}
    d_{\mathrm{ring}}^{\mathrm{inner}}
    -
    d_{\mathrm{peg}}
    \geq
    \epsilon_{\mathrm{clear}}.
\end{equation}
For hanging, the opening of the manipulated object must be compatible
with the rack hook:
\begin{equation}
    w_{\mathrm{handle}}^{\mathrm{inner}}
    -
    d_{\mathrm{hook}}
    \geq
    \epsilon_{\mathrm{hang}}.
\end{equation}
For stacking, the support overlap at the goal configuration must exceed
a minimum ratio:
\begin{equation}
    r_{\mathrm{stack}}
    =
    \frac{
        \operatorname{Area}
        \left(
            B_{\mathrm{upper}}^{xy}
            \cap
            B_{\mathrm{lower}}^{xy}
        \right)
    }{
        \operatorname{Area}
        \left(
            B_{\mathrm{upper}}^{xy}
        \right)
    }
    \geq
    \tau_{\mathrm{stack}}.
\end{equation}
The task-feasibility indicator is
\begin{equation}
    I_{\mathrm{task}}
    =
    \mathbb{I}
    \left[
        \text{all task-specific geometric constraints hold}
    \right].
    \label{eq:task-feasibility}
\end{equation}
These checks reduce the chance that failures observed during policy
rollout are caused by impossible scene configurations rather than by
policy execution under contact dynamics.

\subsection{Rejection Sampling and Scene Instantiation}

Combining all checks, the valid scene distribution is
\begin{equation}
    q_i^{\mathrm{valid}}
    \left(
        \mathbf{T}_i
    \right)
    =
    \frac{
        q_i
        \left(
            \mathbf{T}_i
        \right)
        I_{\mathrm{valid}}
        \left(
            \mathbf{T}_i
        \right)
    }{
        Z_i
    },
    \label{eq:valid-scene-distribution}
\end{equation}
where
\begin{equation}
    Z_i
    =
    \int
    q_i
    \left(
        \mathbf{T}
    \right)
    I_{\mathrm{valid}}
    \left(
        \mathbf{T}
    \right)
    d\mathbf{T}
\end{equation}
is the normalizing constant. We implement sampling from this valid scene
distribution through rejection sampling.

For each object, assets are tested in descending retrieval score. For
each asset assignment, object poses are repeatedly sampled and checked.
A candidate is loaded into Isaac Sim only after passing the inexpensive
relational and geometric checks. Physics settling, motion-planning
feasibility, and camera visibility are then evaluated in the
instantiated environment. If a configuration fails, the object poses are
resampled. If all pose trials fail for one asset assignment, the next
compatible asset is evaluated. The complete procedure is summarized
below.

\begin{algorithm*}[!t]
\caption{Task-Matched Real-to-Sim Environment Construction}
\label{alg:environment-construction}
\begin{algorithmic}[1]
\Require Task instruction $\ell_i^{\mathrm{task}}$; workspace description $\ell_i^{\mathrm{ws}}$; USD asset library $\mathcal{A}$; robot model $\mathcal{R}_i$; maximum pose trials $N_{\mathrm{pose}}$
\Ensure Valid Isaac Sim environment $\mathcal{M}_i$
\State $(\mathcal{G}_i,\mathcal{P}_i)\gets F_{\mathrm{VLM}}(\ell_i^{\mathrm{task}},\ell_i^{\mathrm{ws}})$
\ForAll{$v_j \in \mathcal{V}_i$}
    \State Construct candidate asset set $\mathcal{A}_j^{\mathrm{cand}}$ using semantic, structural, and articulation filters.
    \State Rank $\mathcal{A}_j^{\mathrm{cand}}$ by semantic, attribute, size, and task-role compatibility.
\EndFor
\ForAll{ranked compatible asset assignments $\mathbf{A}$}
    \State Load robot, workspace, and static fixtures.
    \For{$n=1$ to $N_{\mathrm{pose}}$}
        \State Sample object poses $\mathbf{T}_i\sim q_i(\mathbf{T})$.
        \If{$I_{\mathrm{rel}}=0$}
            \State \textbf{continue}
        \EndIf
        \If{$I_{\mathrm{col}}=0$ or $I_{\mathrm{sup}}=0$}
            \State \textbf{continue}
        \EndIf
        \State Instantiate selected USD assets at $\mathbf{T}_i$.
        \State Simulate $H_{\mathrm{settle}}$ physics steps.
        \If{$I_{\mathrm{settle}}=0$}
            \State Remove movable objects and \textbf{continue}.
        \EndIf
        \State Construct task-relevant interaction poses from $\mathcal{P}_i$.
        \If{$I_{\mathrm{reach}}=0$}
            \State Remove movable objects and \textbf{continue}.
        \EndIf
        \If{$I_{\mathrm{view}}=0$ or $I_{\mathrm{task}}=0$}
            \State Remove movable objects and \textbf{continue}.
        \EndIf
        \State Configure physics parameters, cameras, and task-success predicate.
        \State $\mathcal{M}_i\gets(\mathcal{R}_i,\mathcal{W}_i,\mathcal{O}_i,\mathcal{C}_i,\Theta_i,g_i^{\mathrm{task}})$.
        \State \Return $\mathcal{M}_i$
    \EndFor
\EndFor
\State \textbf{raise} environment-construction failure.
\end{algorithmic}
\end{algorithm*}

\subsection{Use in TTR}

The accepted environment is used to roll out the initially trained policy
under physics simulation. The simulation preserves the robot embodiment,
workspace organization, task-relevant object geometry, target relations,
and camera interface of the corresponding real task. At the same time,
valid object-pose variations expose execution outcomes that are not
necessarily present in the original successful demonstrations.

The environment-construction module does not determine which rollouts
should be repaired. After rollout collection, the Score Policy evaluates
the policy observation-action sequence and localizes the first deviation
from successful behavior. The Selector then identifies representative
failures and recoverable repair-start states. The motion planner
operates in the same constructed environment to generate physically feasible,
task-completing repair suffixes that avoid unintended collisions while
permitting task-required contacts. Only successful repair suffixes are
retained for weighted policy retraining.

\begin{figure*}[!t]
    \centering
    \includegraphics[width=0.98\textwidth]{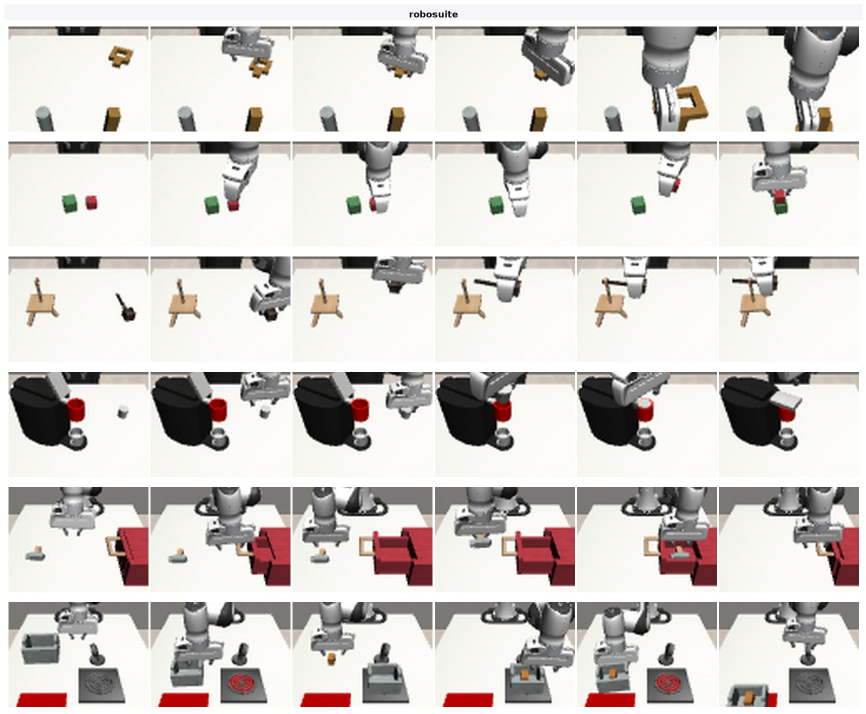}
    \caption{Simulated evaluation tasks (robosuite). Each row is one task (Square, Stack, Threading, Coffee, Hammer Cleanup, Kitchen); columns are uniformly sampled key frames from a demonstration under the agentview camera.}
    \label{fig:appendix-simulation-suite-robosuite}
\end{figure*}

\begin{figure*}[!t]
    \centering
    \includegraphics[width=0.98\textwidth]{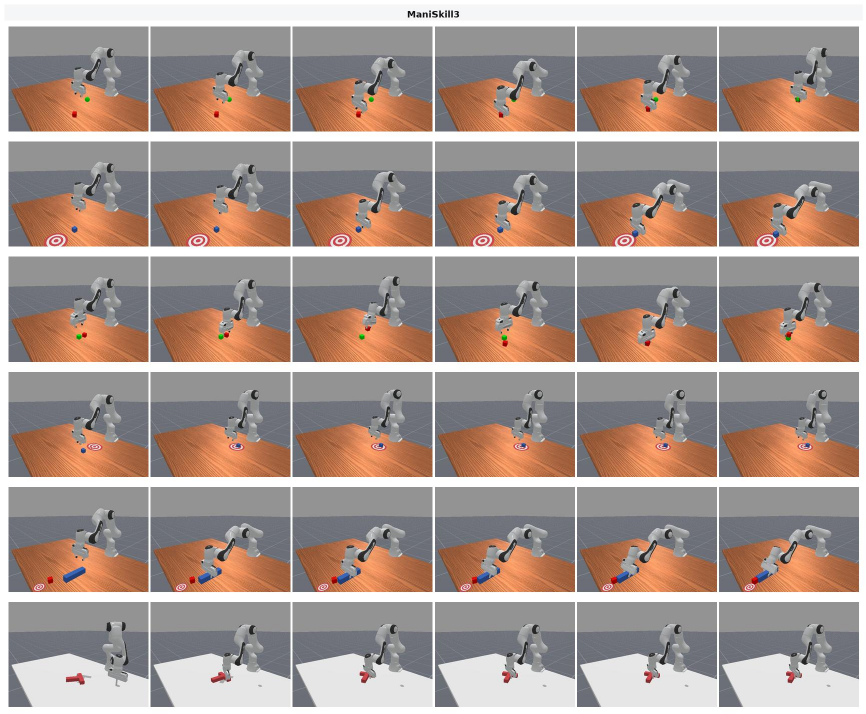}
    \caption{Simulated evaluation tasks (ManiSkill3). Each row is one task (PickCube, PushCube, StackCube, PullCube, PokeCube, PushT); columns are uniformly sampled key frames rendered from a single unified third-person camera.}
    \label{fig:appendix-simulation-suite-maniskill}
\end{figure*}

\subsection{Cameras and Domain Randomization}

The real-robot image experiments use front-view and wrist-view RGB observations. The corresponding simulation tasks use the same named camera roles and a rendered resolution of $640\times480$ before downstream preprocessing. The randomization switches cover background texture, lighting, object texture, object pose, and real-scene Gaussian background replacement. In the real-robot bridge, background replacement is forced for the official detection and repair rollouts when pure-simulation RGB is visually out of distribution.

\section{Score Policy Architecture and Training}
\label{app:score-policy}

The Score Policy follows a two-stage failure-detection template: first learn a scalar score from successful behavior, then calibrate a time-varying conformal band on disjoint successful rollouts. \method uses the resulting score for repair localization rather than for online termination.

\subsection{Representation Module}

For image policies, each score step corresponds to one policy decision chunk. The feature vector combines the policy observation history, encoded camera features, proprioception, and the action context available at the decision step. In the real-to-sim image bridge, the policy uses two RGB views when the task YAML enables `external\_cam\_side' and `wrist\_cam', an observation horizon of $2$, a prediction horizon of $16$, an executed action horizon of $8$, and a $7$-D end-effector action representation. The low-dimensional proprioceptive state used by the bridge has dimension $14$.

For state policies in ManiSkill3 and robosuite, the representation is built from robot state, task-relevant object state, target-relative pose features, and action context. When privileged simulator state is used to rank repair candidates or infer task stage, it is used only during offline simulation data generation. The deployed image policy does not require these privileged state variables.

\subsection{Flow-Matching Score Model}

Let $\varphi_{i,k}$ denote the feature at rollout $i$ and score step $k$. We adapt the logpZO score proposed by FAIL-Detect rather than directly reusing its original model interface. In \method, the score feature is produced by the Representation Module at the policy decision-chunk interface, so it can include camera observations, proprioception, and action context depending on the task domain. The flow network is conditioned on the flow time $s$ but not on the score index $k$; $k$ is used to assemble score trajectories and calibrate the time-varying boundary. We train a flow-matching network only on features extracted from successful policy rollouts. With $\epsilon\sim\mathcal{N}(0,I)$ and $s\sim\mathrm{Unif}(0,1)$,
\begin{equation}
\tilde{\varphi}_{i,k}(s)=\varphi_{i,k}+s(\epsilon-\varphi_{i,k}),\qquad
v_{i,k}=\epsilon-\varphi_{i,k},
\end{equation}
and the network minimizes
\begin{equation}
\psi^\star=\argmin_\psi
\E\left[\left\|f_\psi(\tilde{\varphi}_{i,k}(s),s)-v_{i,k}\right\|_2^2\right].
\end{equation}
At detection time, the one-step mapped latent is $Z_{i,k}=\varphi_{i,k}+f_{\psi^\star}(\varphi_{i,k},0)$ and the scalar score is
\begin{equation}
S_i(k)=\frac{1}{2}\|Z_{i,k}\|_2^2 .
\end{equation}
This one-step mapping is not used as an exact likelihood estimator. It provides a scalar score whose phase-dependent detection boundary is calibrated empirically using disjoint successful rollouts.

\paragraph{Score Policy Training Details.}
The flow network is a conditional 1D U-Net with a sinusoidal flow-time embedding of dimension $128$, channel dimensions $[256,512,1024]$, convolution kernel size $5$, group normalization with $8$ groups, and Mish activations. The continuous flow time $s$ is converted to the integer U-Net timestep $\lfloor100s\rfloor$ during training, and scoring uses the $s=0$ endpoint. Flattened decision-chunk features are padded when necessary and reshaped into a 1D sequence with the configured channel dimension \texttt{logpZO\_in\_dim}. The ordered score index $k$ is stored with each feature and is used only to reconstruct phase-aligned score trajectories for calibration and repair localization. For image policies, feature preprocessing follows the same observation normalization and encoder path as the deployed policy; in the real-robot bridge, robot proprioception is min--max normalized using the policy statistics. We optimize the flow model using Adam with a constant learning rate of $1\times10^{-4}$ and batch size $128$. For the reported Score Policy runs, robosuite and real-robot tasks are trained for $200$ epochs. ManiSkill3 uses $200$ epochs for PickCube, PushCube, PullCube, PokeCube, and PushT, and $100$ epochs for StackCube. Each input representation uses an observation horizon of two policy decision steps.

\paragraph{One-step inference.}
Scoring evaluates the network once at timestep zero without integrating the flow ODE. Discretizing flow time via $\lfloor 100s \rfloor$ places training samples from $s \in [0, 0.01)$ into timestep zero, while the score-step index $k$ orders features along each rollout for calibration outside the network input.

\subsection{Calibration and Outputs}

\paragraph{Calibration Split.}
Successful score trajectories are divided into two disjoint sets, $\Cfit$ and $\Ccal$. Before this split, all successful score trajectories within a task are truncated to the minimum common decision-chunk horizon, and no temporal interpolation is applied. The truncated trajectories are randomly permuted with fixed seed $2027$ and split into $70\%$ $\Cfit$ and $30\%$ $\Ccal$, with at least one trajectory in each split. $\Cfit$ estimates the center trajectory $\mu(k)$ and time-dependent modulation $m(k)$; $\Ccal$ computes trajectory-level nonconformity scores
\begin{equation}
R_j=\max_k\frac{|S_j(k)-\mu(k)|}{m(k)}.
\end{equation}
For the reported experiments, the conformal miscoverage level is $\alpha=0.15$ for ManiSkill3 and robosuite, and $\alpha=0.1$ for the real-robot tasks. The quantile $q_\alpha$ at rank $\lceil(|\Ccal|+1)(1-\alpha)\rceil$ defines the upper band
\begin{equation}
U(k)=\mu(k)+q_\alpha m(k).
\end{equation}
Detection uses the upper band because high latent energy indicates departure from successful behavior. The failure point is the first upper-band crossing:
\begin{equation}
k_{f,i}
=
\min\{k:S_i(k)>U(k)\}.
\end{equation}
If a failed rollout never crosses the band, it is excluded from the repair pool. The local repair-start window terminates at $k_{f,i}$.

\section{Repair-Start Selection and Planner Repair}
\label{app:selector-repair}

The selector has two roles. First, it selects a recoverable start state inside a local window ending at the failure point $k_{f,i}$. Second, the repair-value ranking chooses which localized failures receive planner calls when the retained repair data are limited in number. The task stage $q_i$ is inferred from the task primitive state machine or, when no explicit primitive state is stored, from normalized progress through the rollout. This stage information is used only in the offline simulator.

The initial repair-start candidate is selected using Eq.~(13) of the main paper. If planning fails, \method moves to an earlier snapshot at a fixed interval and retries for at most $R$ rounds. The repair-value ranking rule decides which localized failures receive planner calls when $K_{\mathrm{rep}}$ is smaller than the number of eligible failures.

\paragraph{Repair backends and success checks.}
For ManiSkill3 and Isaac Sim, repair starts from a restored simulator snapshot using simulator object poses or joint states and task-defined goals or offsets: MPlib plans approach and screw-motion segments with gripper commands in ManiSkill3, while cuRobo plans the collision-free approach and inverse-kinematics and gripper primitives execute contact in Isaac Sim. For robosuite, closed-loop behavioral-cloning continuation generates candidate suffixes from the restored state. Across all benchmarks, only suffixes satisfying the task success predicate are retained, and repair generation uses rollouts independent of the final evaluation episodes.

\paragraph{Repair-start control.}
In the w/o selector ablation (Table~\ref{tab:ablation-components}), repair starts are set by backtracking two localized score steps (snapshot indices) from $k_{f,i}$, using the same repair backend and final trajectory count as \method.

\section{Real-World System and Sim-to-Real Details}
\label{app:real}

The real-robot experiments use a Franka Research 3 robot with two Intel RealSense D435 cameras providing front-view and wrist-view RGB observations. Each trial is initialized at one of nine grid positions with $5$ cm spacing and small object or target perturbations. The task is successful only if the final task-specific object relation is completed without manual intervention.

\begin{figure*}[!t]
    \centering
    \includegraphics[width=0.98\textwidth]{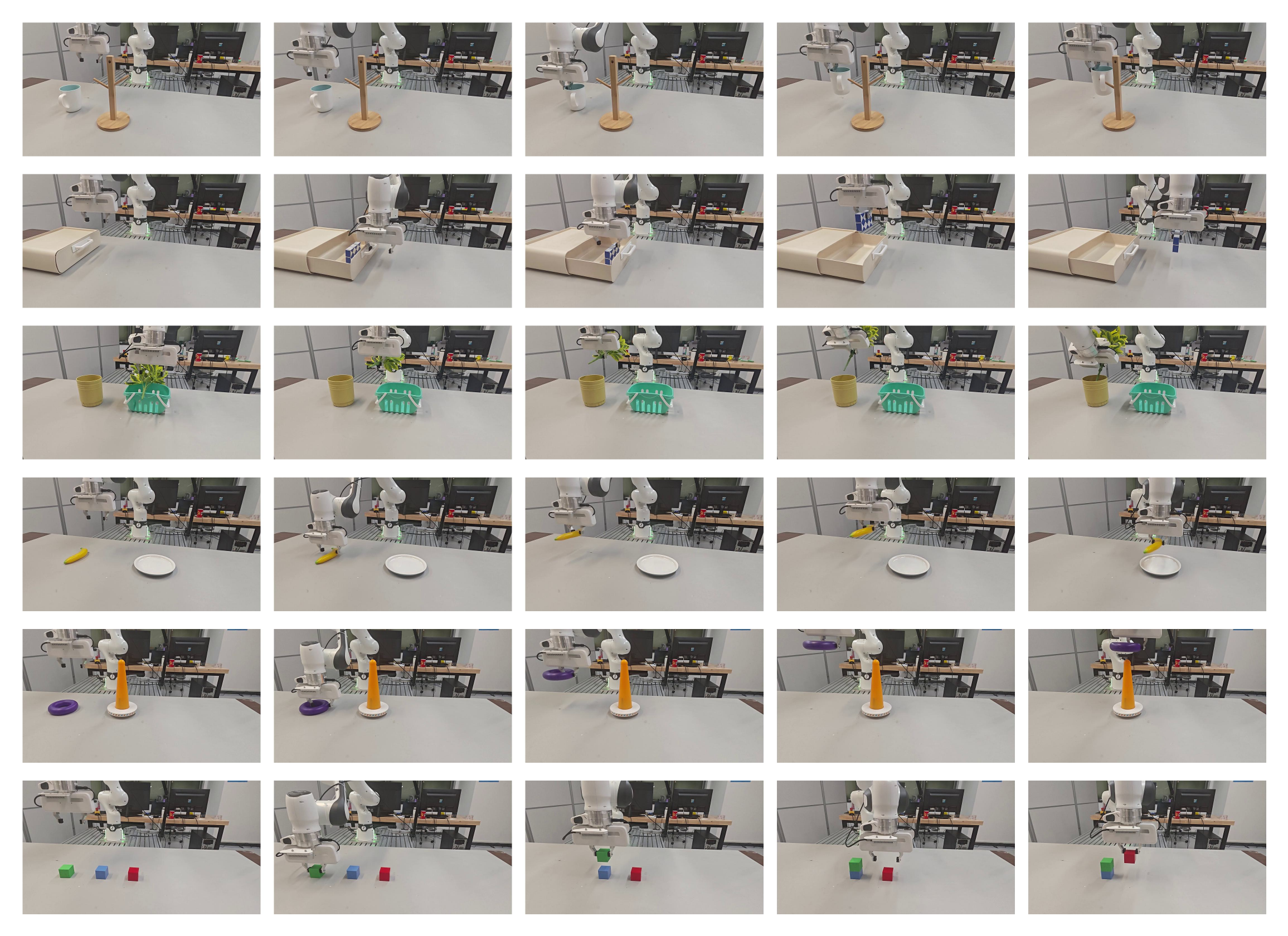}
    \caption{Real-world demonstration process examples across the six tabletop manipulation tasks. Each row shows key frames from one real-robot task execution, covering contact-rich hanging, drawer interaction, insertion, placement, ring, and stacking behaviors.}
    \label{fig:appendix-real-demos-process}
\end{figure*}

The simulator-to-real image bridge uses the same policy observation keys in simulation and hardware. In the background-replacement branch, semantic segmentation masks are used to composite the simulated robot/object foreground with real background images from the side and wrist viewpoints. This branch is used to generate training and detection data; the deployed real policy directly consumes live camera frames.